\PassOptionsToClass{balance=false}{acmart}
\documentclass[acmtog,nonacm]{acmart}
\setcopyright{none}
\authorsaddresses{}
\hypersetup{pdfauthor={Danyal Sarfraz, Raja Mubashar Karim, Muhammad Tufail}}
\newcommand{\dg}{\ensuremath{^\circ}}
\newcommand{\vect}[1]{\mathbf{#1}}
\newcommand{\hdr}[2]{\makebox[#1\linewidth][c]{\sffamily\scriptsize\bfseries #2}}

\begin{document}
\title[Beyond the Captured Views]{Beyond the Captured Views: Angular Coverage and Regularization in Per-Texel Spherical Harmonic Textures}
\author{Danyal Sarfraz}
\affiliation{%
  \institution{Department of Human-Centered Design and Technology, Ulsan National Institute of Science and Technology}
  \city{Ulsan}
  \country{Republic of Korea}}
\author{Raja Mubashar Karim}
\affiliation{%
  \institution{School of Art, Design and Architecture, National University of Sciences and Technology}
  \city{Islamabad}
  \country{Pakistan}}
\author{Muhammad Tufail}
\affiliation{%
  \institution{College of Professional and Continuing Education, The Hong Kong Polytechnic University}
  \city{Hong Kong}
  \country{Hong Kong SAR}}
\begin{abstract}
In dense captures, interleaved test views stay close to the training
cameras. We hold out contiguous camera sectors to measure whether per-texel
spherical harmonic (SH) textures still improve on diffuse textures inside a
gap in coverage. Both textures use the same mesh, UV atlas, and training
photographs. Across 12 arcs in six scenes, the reference degree-3 fit's peak
signal-to-noise ratio (PSNR) advantage over diffuse falls by 1.95--5.56\,dB
from near to far views. A local leverage diagnostic finds poorly supported
directions even on frequently photographed patches.
On the three original core arcs, a single ridge weight keeps degree~3 ahead
of diffuse on all 44 far views. Renders from a Gaussian splatting model
trained on the same photographs supply targets inside the gaps. These
targets let degree~1 outperform the best photo-only SH fit tested on each of
those arcs, with worse LPIPS on Garden. The final asset retains its mesh and
UV atlas and uses two textures and a shader.
\end{abstract}


\begin{teaserfigure}
  \noindent\hdr{.160}{Held-out view}\hdr{.140}{Diffuse}\hdr{.140}{Photo SH3}\hdr{.140}{SH3 + near}\hdr{.140}{2DGS teacher}\hdr{.140}{SH3 + gap}\hdr{.140}{Ground truth}\\[-1pt]
  \includegraphics[width=\textwidth,trim=0 0 0 9.7bp,clip]{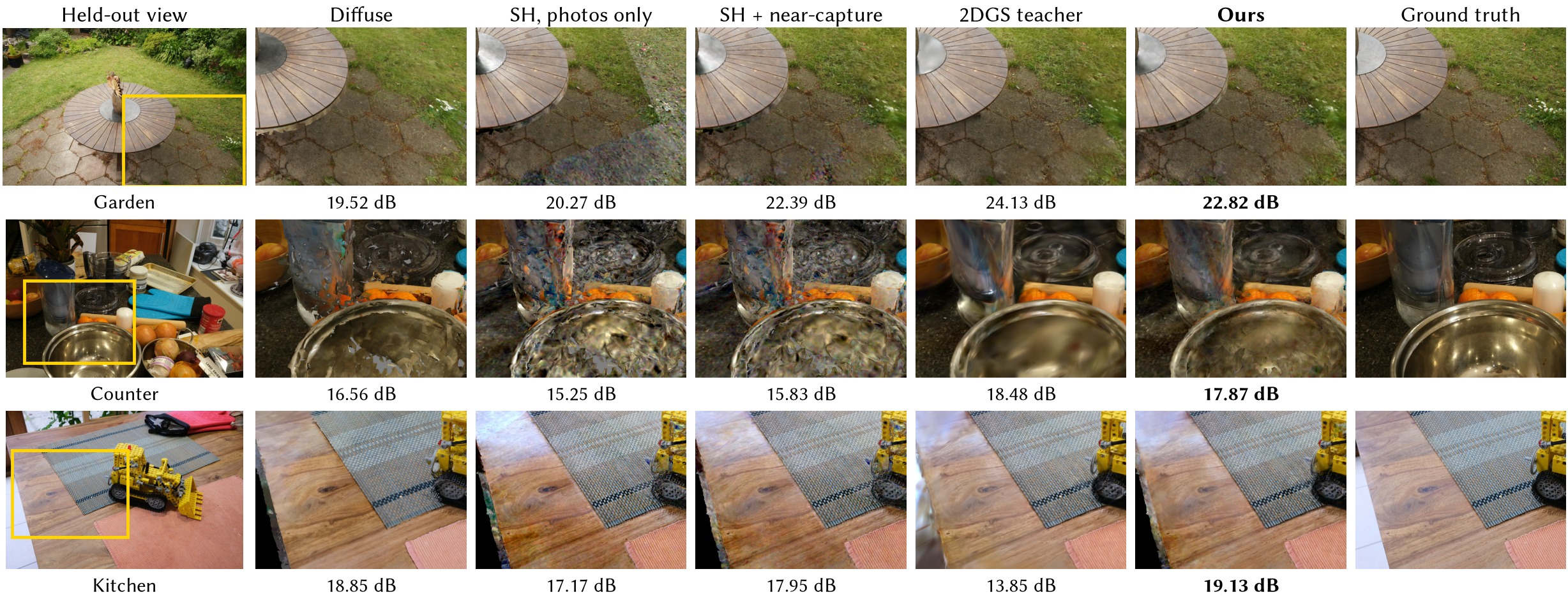}
  \caption{Garden, Counter and Kitchen on the original held-out arcs. The same mesh carries all three SH textures.
  The first is the reference fit to photographs with a weak sparsity penalty. The others add teacher views near the photographs or across gaps in the capture.
  The three views lie within 0.02\,dB of each scene's median gain from gap views (degree~3, seed~0).
  We selected crops within those views to show large local differences. Scores use all mesh-covered pixels
  of the full frame. The Kitchen teacher shows a dark artifact that is absent from the texture.
  The gallery in Supplement~S8 covers all 182 views.}
  \Description{Three rows show paving, a bowl and a wooden tabletop. Yellow boxes identify the crops.
  The gap-supervised texture reduces the speckle visible in the photo-only texture.}
  \label{fig:teaser}
\end{teaserfigure}
\maketitle

\section{Introduction}

Even with accurate geometry, a scan of a varnished tabletop may reproduce
a moving reflection only near the directions from which it was photographed.
A diffuse texture assigns one color to each surface location. Per-texel
spherical harmonics (SH) let a rasterizer vary that color with viewing
direction \citep{wan2025meshlearner}. How much that helps depends on the
directions sampled by the photographs.

Holding out every eighth photograph leaves test views close to training
cameras in densely sampled regions
\citep{barron2022mipnerf360,kerbl2023gaussian}. A viewer who approaches the
scan through a gap may see the same surface from poorly sampled directions,
a longstanding problem in surface light fields
\citep{wood2000surface,palma2013surface,vanhoey2013robust}. We adapt the
sector holdout of \citet{jia2026mindthegap} to compare texture fits
on an existing scan. Within each arc, we fit diffuse and directional
textures to the same training photographs on a fixed mesh and UV atlas.
We compare their peak signal-to-noise ratio (PSNR) on the same covered
pixels as the test directions move farther from those sampled in training.

\begin{figure*}[t]
\centering
\includegraphics[width=\textwidth]{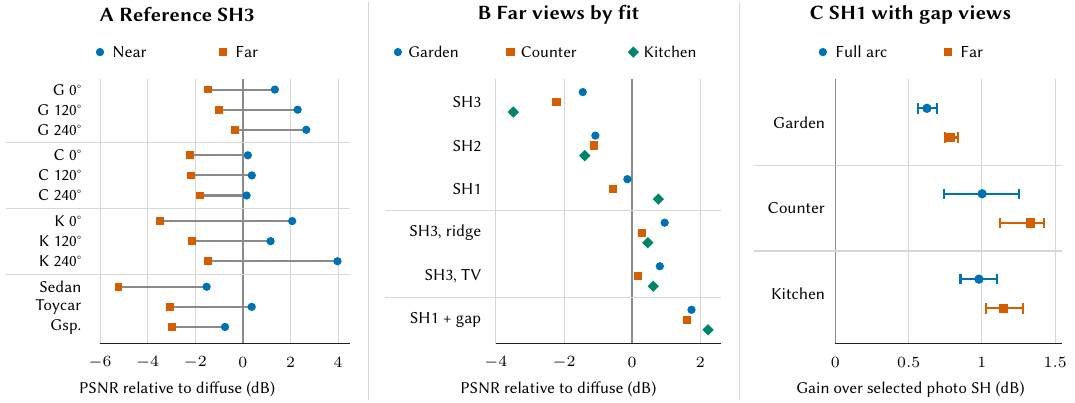}
\caption{Angular coverage and fitting choices on fixed scans. A joins the near ($\theta<15\dg$) and far
($\theta\geq30\dg$) mean differences on each arc for the reference photo SH3 fit.
G, C, K and Gsp.\ denote Garden, Counter, Kitchen and Gardenspheres. Offsets rotate the holdout.
B compares fits on the far views of the three original core arcs. Ridge (weight 0.1) and total variation
(TV, weight 1) act on SH3. C compares SH1 with gap supervision against the photo-only SH setting
with the highest whole-arc test PSNR, including display fades. Bars show pointwise 95\% block intervals
with the selected setting held fixed. All panels use seed~0.}
\Description{The far mean is below the near mean in every row. Ridge and TV move the far mean above
diffuse on all three original core arcs. Gap-supervised SH1 gains further on all three.}

\label{fig:summary}
\end{figure*}

Across 12 arcs in six scenes, the reference degree-3 fit's mean advantage
over diffuse falls from near to far views (Figure~\ref{fig:summary}).
This decline is more consistent across captures than the ranking at
either end of the arc. Most covered test pixels map to cells seen during
training. From the mesh and camera poses, a local SH leverage calculation
identifies poorly supported directions even on frequently photographed
patches.

On the three original core arcs, a common ridge penalty keeps degree~3
ahead of diffuse on every far view. A degree-one texture fitted with
targets from a 2D Gaussian splatting teacher \citep{huang20242dgs} gives
further gains over the strongest tested photo-only fits on those arcs.
The teacher uses the same photographs and provides color targets at
virtual cameras in the gap.

We also render the frozen photo-only diffuse texture at the same cameras.
Those targets favor a zero directional residual and recover less of the
gain than the teacher's predictions. Figure~\ref{fig:teaser} shows examples
with the full teacher. We provide the sector assignments and per-view
scores for comparisons along other viewing paths.

\section{Related Work}

\subsection{Directional Appearance on a Surface}

Projective texturing can blend photographs according to the viewing direction
\citep{debevec1996modeling,buehler2001unstructured}. A surface light field
stores outgoing radiance on a mesh \citep{wood2000surface}, and light field mapping
factorizes it into functions that graphics hardware can evaluate
\citep{chen2002lightfield}. Learned methods can blend source images on a proxy
\citep{hedman2018deep,riegler2021stable} or decode a feature texture with a network
\citep{thies2019deferred}. Each choice moves work between fitting the asset and
rendering it.

NeuRas \citep{liu2023neuras} decodes features on a mesh with a small multilayer
perceptron. It evaluates sideways shifts of the trajectory with a distributional
metric because reference photographs are unavailable there.
Mesh-Learner \citep{wan2025meshlearner} fits SH textures to photographs on meshes
from LiDAR mapping. It holds out every eighth frame on real captures
and measures extrapolation on synthetic Replica trajectories. We use a
photo-only SH fit with a fixed texture resolution and measure extrapolation
directly against withheld real photographs.

MobileNeRF \citep{chen2023mobilenerf} and NeRF2Mesh \citep{tang2023nerf2mesh}
bake features onto triangles, while BakedSDF \citep{yariv2023bakedsdf} stores
spherical Gaussians at vertices. NeRFMeshing \citep{rakotosaona2024nerfmeshing}
fits features on a surface extracted from a radiance field. MODL
\citep{burgdorfer2026modl} jointly optimizes a watertight object mesh and
per-vertex SH. REFRAME \citep{ji2024reframe} refines vertex
positions and normals and queries an environment map in the reflected direction,
following Ref-NeRF \citep{verbin2022refnerf}. We include REFRAME as an external
comparison. Our textures reproduce appearance under the captured lighting.
Recovering materials for relighting, as in nvdiffrec
\citep{munkberg2022nvdiffrec}, requires a different image formation model.

\subsection{Fitting Incomplete Directional Samples}

\citet{wood2000surface} removed a cone of views from a surface light field.
Sharing information between surface points recovered a highlight in the gap
better than a regularized fit at each point. \citet{coombe2006incremental} observed
oscillation near the edge of a sparsely sampled region and used local low-order
fits. For SH, restricting samples to part of the sphere can leave small eigenvalues
in the least-squares system and give large coefficients \citep{lam2006noise}.
Ridge penalties stabilize fits with too few observations \citep{zhang2018slfcompression}.
An opaque surface point is seen only from its upper hemisphere. Hemispherical
bases \citep{gautron2004hemispherical} place all their functions there, whereas
half of each SH function lies below the surface. With reflected directions,
$\vect n\cdot\vect r=\vect n\cdot\vect v$, so observations and queries at one
normal stay in the upper hemisphere. Bilinear sharing across normals can
still bring the lower half into play. We use SH, as the splat teachers do,
and do not compare a hemispherical basis.

The closest classical intervention is that of \citet{palma2013surface}.
They estimate a diffuse texture from video and fit the remaining color with
directional harmonics. Virtual samples with zero residual reduce ringing in
unobserved directions. \citet{vanhoey2013robust} regularize poorly sampled
directional functions toward a constant color. These studies motivate two of our
controls, penalizing the coefficients during training and fading the fitted
residual at render time. The latter shares the goal of virtual zero-residual
samples but acts after the fit.

In a radiance field, expressive view dependence can reproduce the input photographs
with incorrect geometry \citep{zhang2020nerfpp,zhu2023vdnnerf}.
\citet{wang2026surfaces} relate errors in geometry to apparent directional
frequencies created by parallax. A texture edge that is slightly misplaced on a
mesh can thus produce a strong angular signal even if the physical surface is matte.
Sparse-view Gaussian splatting studies report overfitting of high-degree SH
\citep{fang2026dropping,zhou2026dvshgs}. \citet{miazga2026beyond} also find that
greater directional expressivity can hurt under sparse observations and suggest
supervision at unseen views. A fixed mesh makes it possible to examine this
trade-off without updating geometry.

\subsection{Viewpoint Selection and Evaluation}

Small differences in image preparation or evaluation protocol can change the order
of novel-view synthesis methods \citep{kulhanek2025nerfbaselines}. Recording a
separate test trajectory \citep{warburg2023nerfbusters}, withholding traversals
\citep{han2025euvs} and withholding elevations \citep{chen2025splatformer,li2025evpgs}
test different departures from the training views. ExtraNeRF
\citep{shih2024extranerf} and ViewExtrapolator \citep{liu2024viewextrapolator}
address unobserved regions using diffusion priors.

We build on the sector evaluation of \citet{jia2026mindthegap}. They sort cameras
by azimuth, hold out a contiguous sector with the same number of images as every-eighth
evaluation, and observe ranking reversals for splat representations. They also
truncate SH at rendering to study the contribution of directional color.
Here we fix the angular width of the missing region and refit textures of each
degree. Fixing the width gives multiple distances within one sector but changes
the number of training photographs relative to the interleaved split.
Our primary comparison is between representations within a sector.

\subsection{Supervision from a Radiance Field}

Distillation \citep{hinton2015distilling} can transfer a radiance field to
a representation that is less expensive to render. Examples include baking
appearance into a sparse grid \citep{yu2021plenoctrees,hedman2021snerg}
and training many small networks \citep{reiser2021kilonerf}. R2L
\citep{wang2022r2l} fits a neural light field to images rendered from a NeRF.
Neural duplex radiance fields \citep{wan2023duplex} first learn from rendered
views on two meshes extracted from a NeRF, then refine on photographs.
SMERF \citep{duckworth2024smerf} trains a streamable real-time representation
of large scenes by distillation from a larger radiance field.
RegNeRF \citep{niemeyer2022regnerf} and FSGS \citep{zhu2024fsgs} constrain unseen
views through image or depth priors. Difix3D+ \citep{wu2025difix3d} corrects
predicted images and uses them to update the source representation.

Several methods extract surfaces from splats
\citep{guedon2024sugar,huang20242dgs,guedon2025milo}. MEGA
\citep{liao2026mega} renders a 3DGS teacher from sampled cameras around a
segmented object to train a neural surface, then extracts a watertight mesh.
Its virtual views supervise the reconstruction of geometry. We use virtual
views to constrain directional color on a fixed mesh. Other methods attach textures
to the primitives \citep{rong2025gstex,chao2025textured} or learn a global
mapping \citep{xu2024texturegs}. In the atlas of \citet{kelkar2026bake},
surfels still carry directional color. NeST \citep{zhang2025nest} can bake
an RGB texture onto a mesh extracted from its surfels. Here the input mesh
comes from a separate reconstruction and the texture itself must carry
the directional component after the teacher is discarded.

FisherRF \citep{jiang2024fisherrf} selects cameras at which to acquire new
observations. The virtual cameras in our study supply predictions from a
model trained on the available photographs. Their accuracy can vary with the
distance from those photographs, so we compare near and gap cameras as well
as photo-only fits with fewer coefficients.

\subsection{Positioning}
\label{sec:positioning}

The missing-cone experiment of \citet{wood2000surface} illustrates the
effect of missing directions on a surface light field. A sector defined
by camera azimuth \citep{jia2026mindthegap} can leave one surface patch
visible from many directions and another visible only at grazing angles.
We measure the paired PSNR difference along the held-out arc and use
per-cell SH leverage to estimate directional support on the visible surface.

Truncating a fitted SH model measures what the higher bands contribute
to that fit. Refitting each degree on the same mesh lets the lower bands
adjust and measures the effect of choosing a smaller model from the outset.

The virtual samples of \citet{palma2013surface} favor a return to the
surface's diffuse color. Following distillation approaches that supervise
one model with renders from another \citep{wang2022r2l,wan2023duplex}, we
compare these diffuse targets with renders from a second model of the same
capture. We vary target color, weight and camera placement on the same
student mesh and evaluate against photographs withheld from both models.

To our knowledge, no prior study of fixed scans has measured how the
PSNR advantage of per-texel SH over diffuse texturing varies with the
camera-axis angle $\theta$. This measurement
distinguishes a decline in relative accuracy with angle from a reversal
of the ranking between two specific fits.

\section{Fitting Directional Appearance on a Fixed Mesh}

\label{sec:method}

\begin{figure*}[t]
  \centering\includegraphics[width=\textwidth]{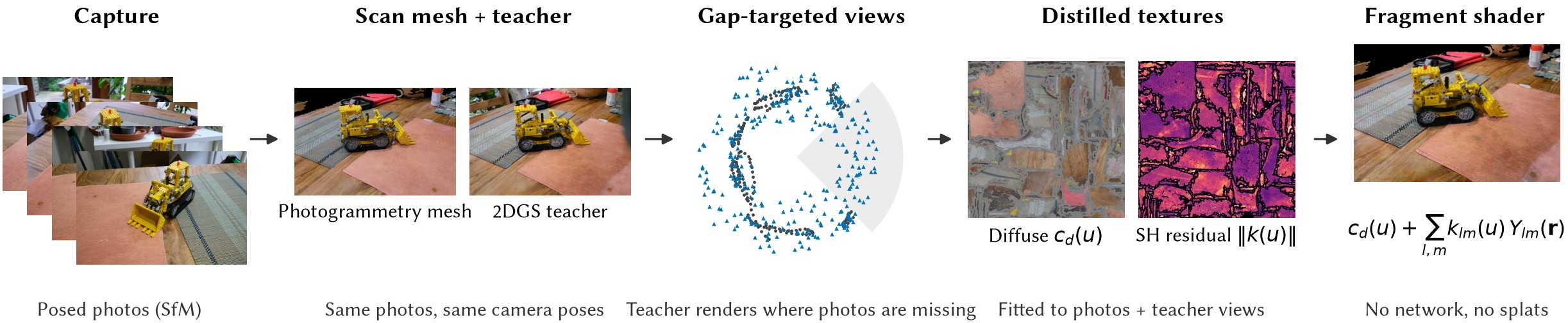}
  \caption{From posed photographs to a textured asset. The mesh and the 2DGS teacher
  share the training photographs and coordinate frame. Rendering the teacher from
  virtual cameras supplies targets for fitting the two textures. The atlas detail
  shows diffuse color and SH coefficient magnitude on Kitchen. Only the textured
  mesh and a shader are needed at run time.}
  \Description{A diagram connects input photos to a mesh and a teacher, virtual cameras
  around a missing arc, two UV textures and a shaded view of the mesh.}
  \label{fig:overview}
\end{figure*}

We refit each texture on the same reconstruction while varying the
degree, the regularizer or the directions contributing to the loss
(Figure~\ref{fig:overview}). Repeating the supervision comparison
with a diffuse texture measures the gain possible when the student
cannot vary its color with direction.

\subsection{What a Texel Stores}
\label{sec:model}

For a surface point with UV coordinate $u$, shading normal $\vect n$ and unit
direction $\vect v$ toward the camera, the shader evaluates
\begin{equation}
\begin{aligned}
  \vect r &= 2\,(\vect n\cdot\vect v)\,\vect n-\vect v,\\
  c(u,\vect v)&=c_d(u)+\sum_{l=1}^{L}\sum_{m=-l}^l k_{lm}(u)\,Y_{lm}(\vect r).
\end{aligned}
\label{eq:model}
\end{equation}
Here $c_d$ is RGB diffuse color, $Y_{lm}$ are real spherical harmonics
\citep{ramamoorthi2001efficient} and $k_{lm}$ are RGB coefficients.
The constant band resides in $c_d$. We call the model with no directional terms
\emph{diffuse}. SH1, SH2 and SH3 add 3, 8 and 15 coefficients per color channel,
respectively. We store diffuse color at $4096^2$ and the directional coefficients
at $2048^2$ unless otherwise stated.

\emph{Per-texel} refers to where the parameters are stored. Both texture
lookups use bilinear filtering, so one observation can update four locations
in each texture. Nearby surface points share weights on a coarse coefficient
grid, and in a fragmented atlas even points on different UV charts can share
a sampling footprint. We keep
the atlas and sampler fixed in comparisons at a given resolution. The extent to
which this coupling affects angular extrapolation remains open.

We use reflected directions as in Ref-NeRF and REFRAME. At one fixed normal,
the map from $\vect v$ to $\vect r$ rotates the sphere by $\pi$ about $\vect n$.
Rotation preserves each SH band \citep{ivanic1996rotation}. Switching direction conventions therefore changes
the coordinates of a single local fit without changing its capacity. Shared
coefficients at different normals complicate this equivalence. Supplement~S5.1 gives
the derivation and measured differences.

Equation~\eqref{eq:model} also explains why a constant-color target can
constrain a directional fit. Two sets of coefficients may predict nearly
identical colors at the training directions and differ at a new one.
Evaluating the loss there distinguishes those fits even if the target
equals the color of a nearby photograph. A new direction changes which
combination of coefficients the loss constrains.

\subsection{Where to Add Views}
\label{sec:views}

We train a 2DGS teacher on the same training photographs and render it at up to 300
virtual cameras. Each target pixel receives weight
\begin{equation}
  w=\alpha\exp\!\left(-d^2/(2\sigma^2)\right),
  \label{eq:confidence}
\end{equation}
where $\alpha$ is accumulated opacity. The distance $d$ to the nearest training
camera center is in units of camera spacing, the median nearest-neighbor distance
among training centers. Opacity discounts rays on which the teacher sees little.
The second factor downweights distant views on the assumption that the
teacher is less reliable there. This can deprive the texture of supervision
precisely where it has the least support.

We compare two policies. \emph{Near views} interpolate neighboring training poses
with jitter and use $\sigma=2$. For \emph{gap views}, half of the candidate pool
comes from rotating training cameras around the capture's vertical axis by up to
$90\dg$ in either direction. We set $\sigma=100$, which makes the distance factor
nearly constant over the capture while retaining opacity weighting. A greedy planner
selects candidates that add directions at visible surface points. Its own distance
penalty is strong for near views and nearly flat for gap views.

Because the policies differ in both placement and weighting, we isolate the
effect of weighting by restoring the distance penalty in the loss at the same
gap cameras.
We also compare two selections from a common pool of cameras spread over a spherical
band (Supplement~S1). We knew the width and axis of the missing sector when we
chose the rotation range. Candidate generation uses the training poses and mesh. We fixed
the rotation and weighting settings before the first gap run on Garden
and retained them across scenes.

\subsection{Fitting and Export}

We ray-cast the fixed mesh once per view. The shading normal determines the
reflected direction. We cache the UV coordinate, depth, view and reflected
directions, a parallax step and a coverage mask at each pixel. Fitting samples
these buffers. Height and parallax correction are disabled on real captures.
Let $\langle f\rangle_q=\sum_i q_i f_i/\max(\sum_i q_i,10^{-8})$, with the sums taken
over all pixels in the patches from one source at a step. Write $M$ for
mesh coverage, $I$ for a photograph, $T$ for a teacher image and $\hat I$
for the prediction at the corresponding camera. We minimize
\begin{equation}
\begin{aligned}
\mathcal L={}&\langle |\hat I-I|\rangle_M
      +0.8\,\langle |\hat I-T|\rangle_{Mw}\\
 &+0.2\,\langle 1-\mathrm{SSIM}(\hat I,T)\rangle_{Mw}
      +10^{-4}\,\overline{|k|}.
\end{aligned}
\label{eq:loss}
\end{equation}
We average absolute errors over RGB channels and normalize the two sources
separately. Changing the patch mix changes the samples contributing to each
mean while preserving the loss weights. The teacher terms follow
\citet{kerbl2023gaussian} and are omitted for photo-only fits.
The final term averages absolute values over the entire directional
coefficient array, including all grid locations, bands $l\geq1$ and color
channels. It is zero for diffuse. For the local SSIM term we set both
images to black at zero-weight pixels, clamp the prediction to $[0,1]$
and average the channel scores using a $7\times7$ Gaussian window with
standard deviation 1.5 pixels.

The ridge and TV terms act on the bilinearly sampled directional
coefficients. Let $K(u)$ collect these values across color channels at
UV position $u$. A ridge penalty adds
$\lambda\langle\|K(u)\|_2^2\rangle_M$ to the photo loss. The TV alternative
adds $\lambda\langle\sum_{a=1}^2\|K(u+e_a)-K(u)\|_1\rangle_M$,
where $e_a$ is one coefficient texel along the positive $a$th UV axis.
Both retain the global sparsity term in Equation~\eqref{eq:loss}.
Ridge discourages large directional coefficients at observed locations.
TV allows a large coefficient if nearby texels carry similar values.
These penalties differ from reducing the degree, which removes whole
bands even where the photographs constrain them well.

We use Adam \citep{kingma2015adam} with $\beta=(0.9,0.99)$. Initial
learning rates of 0.01 for diffuse and 0.005 for SH decay exponentially
by a factor of ten over 20,000 steps. We draw 32 patches of
$64\times64$ pixels per step. With a teacher, each source supplies half of the
patches. A photo-only fit thus draws 640,000 photo patches. A supervised
fit draws 320,000 photo patches and 320,000 virtual patches. The comparison
holds the number of steps and total patches fixed while changing the mix.
At export, the shader evaluates Equation~\eqref{eq:model} from
quantized textures with mipmaps. The evaluation in Sections~\ref{sec:hidden}--\ref{sec:glossy}
uses the fitted textures at the finest level. Section~\ref{sec:cost} treats the
costs and fidelity of the exported version separately.

\section{Experimental Setup}
\label{sec:setup}

\subsection{Captures and Holdouts}

We first evaluated the pipeline on Garden, an outdoor capture with fine
foliage from Mip-NeRF~360 \citep{barron2022mipnerf360}. We added Counter
and Kitchen from the same dataset to check whether the results carried
over to indoor scenes with different surfaces. Counter contains a steel
bowl and glassware, and Kitchen contains glossy plastic and a varnished
tabletop. Strong reflections occupy little image area in these three core
scenes. For the glossy scenes,
we use the three real captures evaluated in Ref-NeRF.
\citet{verbin2022refnerf} captured Sedan and used Toycar and Gardenspheres
from \citet{hedman2021snerg}. The scenes feature glossy paint, chrome
wheels and dark glazed spheres, respectively.

\begin{table}[t]
  \caption{Photograph counts and proximity to the nearest training camera on the original arcs. Distances use camera spacings. Angles compare optical axes. On the glossy scenes the interleaved split supplies the auxiliary mask teacher.}
  \label{tab:splits}
  \centering\footnotesize\setlength{\tabcolsep}{3pt}
  \begin{tabular}{@{}lcccc@{}}
    \toprule
    & Interp. & \multicolumn{3}{c}{Extrapolation} \\
    \cmidrule(l){3-5}
    & train / & train / & distance & angle \\
    Scene & test & test & mean (max) & mean (max) \\
    \midrule
    Garden  & 161 / 24 & 136 / 49 & 3.4 (6.4)  & $23.7\dg$ ($42.4\dg$) \\
    Counter & 210 / 30 & 179 / 61 & 8.2 (14.1) & $20.7\dg$ ($38.9\dg$) \\
    Kitchen & 244 / 35 & 207 / 72 & 7.3 (14.0) & $18.9\dg$ ($41.4\dg$) \\
    \midrule
    Sedan & 138 / 20 & 121 / 37 & 4.6 (8.0) & $25.6\dg$ ($48.4\dg$) \\
    Toycar & 106 / 16 & 88 / 34 & 1.9 (4.8) & $17.3\dg$ ($34.9\dg$) \\
    Gardenspheres & 132 / 19 & 110 / 41 & 3.1 (5.7) & $21.7\dg$ ($38.7\dg$) \\
    \bottomrule
  \end{tabular}
\end{table}

\begin{figure*}[t]
  \centering\includegraphics[width=\textwidth]{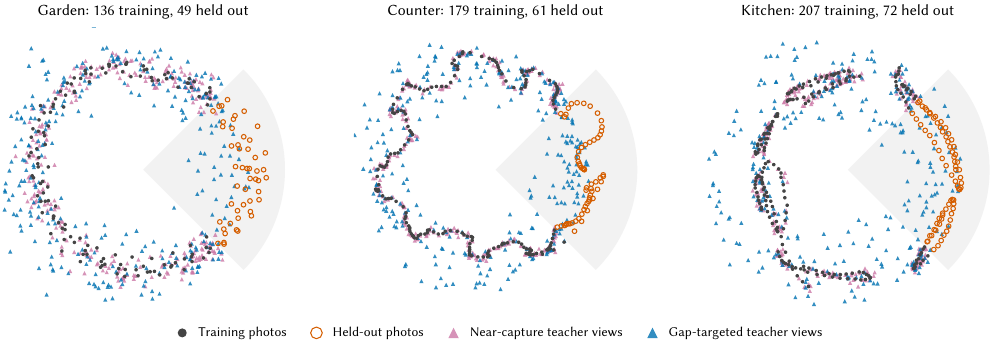}
  \caption{The original arcs, seen from above. We withhold photographs in the shaded
  sector at all elevations. Of 300 near views, 3, 2 and 1 land in the sector on
  Garden, Counter and Kitchen. Of 300 gap views, 40, 69 and 57 do.}
  \Description{Three plans of training and test cameras show how rotating cameras
  around the scene fills a sector left nearly empty by interpolation.}
  \label{fig:cameras}
\end{figure*}

For each capture we remove all cameras within $45\dg$ of the first photograph's
azimuth on either side of the vertical axis (Figure~\ref{fig:cameras}). We call
this the \emph{original arc}. For each core scene we repeat the procedure
with the center offset by $120\dg$ and $240\dg$. The nine arcs thus cover
three scenes at three positions each. Each arc has its own training set,
mesh, atlas and teacher. We use the original arcs for the detailed controls.

Three quantities describe a camera's position. Azimuth determines membership in
the held-out sector. For each test camera we find the training camera closest in
Euclidean distance and report both that distance in camera spacings and the angle
$\theta$ between the two optical axes (Table~\ref{tab:splits}). A camera can be
close in position and look in a different direction. Neither quantity measures
the distribution of directions seen by an individual texel.

For comparison, the \emph{interleaved split} holds out every eighth photograph.
On Garden the test cameras are about one spacing and $7\dg$ from training cameras
on average. On Counter and Kitchen the maximum distances are 1.4 and 1.9 spacings.
We also retain a sparse Garden comparison using 35 training photographs and the
same 24 interleaved test views.

\subsection{Geometry, Atlases and Teachers}
\label{sec:meshes}

All splits use the camera calibration from structure from motion on the full
capture. For each arc, we restrict the sparse reconstruction to training images
before dense COLMAP multi-view stereo \citep{schoenberger2016sfm,schoenberger2016mvs}
and screened Poisson reconstruction \citep{kazhdan2013screened}. The held-out
photographs thus participate in pose estimation. The interleaved and sparse
comparisons use geometry reconstructed from all photographs. Supplement~S1
reports the effect of using that geometry on the original arcs.

We simplify the meshes to 286k--300k faces \citep{garland1997surface} and use
xatlas \citep{young2018xatlas}. On the six core meshes for the interleaved and
original-arc splits, the sum of UV triangle areas occupies about 22--29\% of
the atlas. At $2048^2$, the median chart spans just 4--7 texel areas. These
are continuous areas, so a chart of that size need not contain that many
independent samples. We request four pixels of padding at that
resolution with bilinear-aware packing. A target spacing alone does not guarantee separation under filtering.

The meshes cover 83\%, 81\% and 88\% of test pixels on the original core arcs
and 87\%, 88\% and 89\% on the glossy scenes, in the order of Table~\ref{tab:splits}.
Several reflective objects reconstruct poorly. Counter's bowl has holes and
the spheres in Gardenspheres are visibly corrugated. The experiment keeps
these errors in the input geometry.

Each teacher trains for 30,000 iterations with the authors' 2DGS implementation
and renders with gsplat \citep{ye2024gsplat}. We use the default settings except
that both Gardenspheres teachers stop densification at iteration 7,500 to fit
GPU memory. We also compare a 3DGS teacher \citep{kerbl2023gaussian} at the
same virtual cameras on the three original core arcs.

\subsection{Comparisons and Selection}
\label{sec:compared}

We use \emph{photo SH3} for the reference degree-3 texture fitted
to photographs with the $10^{-4}$ sparsity term. \emph{SH3 + gap} adds
the gap policy to that fit. The same convention applies at lower degrees.

To measure the effect of the supervision policy at a given degree, we hold
the mesh, atlas, resolution, photographs, step count, SH basis and shader
fixed. At degree zero, any gain comes from a change in base color.

For each original core arc, we select the photo-only baseline
retrospectively as the fit with the highest mean PSNR over the full test arc.
The \emph{fit grid} has ten settings.
Alongside the reference it includes degrees 1 and 2, a $512^2$ SH3 grid,
ridge weights 0.1, 1 and 10, and TV weights 0.01, 0.1 and 1. Each fit
changes one setting. We use the selected fit for all metrics and angular
groups on that arc. Three later fits extend the ridge settings:
weights 0.03 and 0.01 at degree 3, and weight 0.1 at degree 1. None of
them wins on any arc (Section~\ref{sec:regularization}), so the selection
and the tables use the original grid.

For PSNR the \emph{expanded comparison} adds a view-direction fit, the
final fit from the early-stopping run and 14 display settings. We fade
the directional term of photo SH1 or SH3 by $\exp[-(\phi/s)^2]$, with
$s\in\{5,10,15,20,30,45,60\}\dg$. Here $\phi$ is the local angle to
the closest observed viewing direction, quantized on a $16\times16$
octahedral grid per cell of a $1024^2$ atlas grid. Unobserved cells
use $180\dg$. This control uses the texture's own diffuse estimate in
poorly sampled directions. Recorded means at earlier checkpoints do
not displace a winner and lack the per-view scores needed for resampling.

We repeat selection within each bootstrap draw, choosing a single setting
on the full resampled arc before scoring its angular groups.

We also compare unstructured lumigraph rendering (ULR)
\citep{buehler2001unstructured}, a neural texture following NeuRas, and REFRAME.
ULR and the neural texture share our mesh, while REFRAME uses it as a
starting point and refines the geometry. The splat teachers have their own
geometry. Supplement~S3 documents
the implementations and the common scoring mask.

\subsection{Measurements}

We measure PSNR and SSIM \citep{wang2004ssim} over pixels covered by the fixed
mesh, including for other renderers. LPIPS \citep{zhang2018lpips}
uses AlexNet on the full frame with uncovered pixels black in both images.
These scores assess appearance where the scan supplies geometry. Unless specified,
we first compute a score per photograph, then average paired differences over
photographs within a scene.

For photograph $i$ let $d_i$ be the PSNR of a specified fit minus that
of diffuse at the same view. We report the mean of $d_i$ for the full
arc and for near ($\theta<15\dg$), middle ($15\dg\leq\theta<30\dg$)
and far ($\theta\geq30\dg$) groups. The primary contrast for each arc is
\[
 C=\operatorname{mean}_{\rm near} d_i-\operatorname{mean}_{\rm far} d_i.
\]
A positive $C$ means the advantage shrinks. Both group means can be
positive or both negative. This contrast also avoids interpreting the
changing proportion of far views as a change in the texture itself.

Adjacent photographs are correlated. We resample contiguous blocks of
ten views with replacement in filename order, wrap at the end of the
arc and truncate the concatenated blocks to the original count. Each
of 10,000 draws keeps methods paired and carries the group labels with
the views. For $C$ we require both groups in the same draw. We omit
draws missing a required group and report the 2.5th and 97.5th percentiles
of the rest. We check block lengths 5 and 20 and vary the angular cutoffs
separately (Supplement~S2.3). Intervals are pointwise and conditional on the fitted
textures and trajectory. The additional comparisons are exploratory.

Three runs of the principal fits on the original core arcs vary only
the seed for patch sampling. Tables and counts of individual views refer
to seed~0 unless specified. We keep these counts separate from means
over training runs.

\begin{table}[t]
  \caption{Illustration across protocols. Mean PSNR differences (dB) on interleaved views (I) and original arcs (E). The first two rows use photographs alone. The last adds gap views to SH3. Photo counts and mesh construction also change.}
  \label{tab:reversal}
  \centering\footnotesize\setlength{\tabcolsep}{2.8pt}
  \begin{tabular}{@{}lcccccc@{}}
    \toprule
    & \multicolumn{2}{c}{Garden} & \multicolumn{2}{c}{Counter} & \multicolumn{2}{c}{Kitchen} \\
    \cmidrule(lr){2-3} \cmidrule(lr){4-5} \cmidrule(l){6-7}
    Comparison & I & E & I & E & I & E \\
    \midrule
    SH3 vs. diffuse & $+2.83$ & $-0.36$ & $+2.89$ & $-1.04$ & $+4.55$ & $-0.34$ \\
    SH3 vs. SH1 & $+0.74$ & $-0.89$ & $+1.11$ & $-1.03$ & $+1.26$ & $-2.28$ \\
    Adding gap views & $-0.11$ & $+2.27$ & $-0.10$ & $+2.64$ & $-0.15$ & $+1.86$ \\
    \bottomrule
  \end{tabular}
\end{table}

\begin{table*}[t]
\caption{Reference photo SH3 minus diffuse, in dB. Each group reports its size and mean paired difference.
$C$ compares the near and far means on the same arc. The interval resamples both groups jointly in
ten-view blocks. Each row holds the mesh, atlas and training photographs fixed. The first nine rows
represent three scenes, each at three sector offsets.}
\label{tab:within}
\centering\small
\begin{tabular*}{\linewidth}{@{\extracolsep{\fill}}ll rr rr rr rr rr@{}}
\toprule
& & \multicolumn{2}{c}{Near $<15\dg$} & \multicolumn{2}{c}{Middle} & \multicolumn{2}{c}{Far $\geq30\dg$} & \multicolumn{2}{c}{Full arc} & \multicolumn{2}{c}{Near minus far}\\
\cmidrule(lr){3-4}\cmidrule(lr){5-6}\cmidrule(lr){7-8}\cmidrule(lr){9-10}\cmidrule(l){11-12}
Scene & Offset & $n$ & Mean & $n$ & Mean & $n$ & Mean & $n$ & Mean & $C$ & 95\% interval\\
\midrule
Garden & 0\dg & 14 & $+1.34$ & 19 & $-0.71$ & 16 & $-1.45$ & 49 & $-0.36$ & $+2.79$ & $[+2.52, +2.98]$ \\
 & 120\dg & 12 & $+2.30$ & 20 & $+0.25$ & 16 & $-1.00$ & 48 & $+0.34$ & $+3.30$ & $[+2.81, +3.77]$ \\
 & 240\dg & 13 & $+2.66$ & 18 & $+0.54$ & 14 & $-0.34$ & 45 & $+0.88$ & $+3.01$ & $[+2.23, +3.62]$ \\
\midrule
Counter & 0\dg & 17 & $+0.21$ & 30 & $-1.20$ & 14 & $-2.22$ & 61 & $-1.04$ & $+2.43$ & $[+0.99, +3.46]$ \\
 & 120\dg & 13 & $+0.38$ & 30 & $-2.55$ & 10 & $-2.19$ & 53 & $-1.76$ & $+2.57$ & $[+0.16, +4.51]$ \\
 & 240\dg & 20 & $+0.16$ & 26 & $-1.54$ & 9 & $-1.79$ & 55 & $-0.97$ & $+1.95$ & $[+0.60, +2.83]$ \\
\midrule
Kitchen & 0\dg & 31 & $+2.07$ & 27 & $-1.48$ & 14 & $-3.49$ & 72 & $-0.34$ & $+5.56$ & $[+4.36, +6.53]$ \\
 & 120\dg & 17 & $+1.17$ & 19 & $-0.83$ & 38 & $-2.14$ & 74 & $-1.05$ & $+3.31$ & $[+1.52, +4.11]$ \\
 & 240\dg & 20 & $+3.97$ & 15 & $+0.51$ & 34 & $-1.47$ & 69 & $+0.54$ & $+5.44$ & $[+3.96, +6.41]$ \\
\midrule
Sedan & 0\dg & 10 & $-1.52$ & 12 & $-3.86$ & 15 & $-5.22$ & 37 & $-3.78$ & $+3.70$ & $[+3.32, +4.05]$ \\
Toycar & 0\dg & 16 & $+0.37$ & 15 & $-1.50$ & 3 & $-3.05$ & 34 & $-0.76$ & $+3.42$ & $[+2.54, +4.22]$ \\
Gardenspheres & 0\dg & 13 & $-0.75$ & 19 & $-2.10$ & 9 & $-2.97$ & 41 & $-1.86$ & $+2.22$ & $[+1.84, +2.46]$ \\
 
\bottomrule
\end{tabular*}
\end{table*}

\section{Results}

\subsection{The SH Advantage Shrinks with Viewing Angle}
\label{sec:hidden}

On Kitchen, the whole-arc difference between photo SH3 and diffuse
is just $-0.34$\,dB. Among the 31 photographs with $\theta<15\dg$,
the same SH3 texture leads by 2.07\,dB. Among the 14 with
$\theta\geq30\dg$, it trails by 3.49\,dB. The near-to-far decline
is 5.56\,dB, with a 95\% interval of [4.36, 6.53]\,dB.

Across the 12 arcs in Table~\ref{tab:within}, the near-to-far declines range
from 1.95 to 5.56\,dB, and every interval for the contrast lies above zero.
On all nine core arcs the near mean is positive and
the far mean negative, even though three full-arc means favor SH3.
On two of the three glossy captures the near mean is already negative.
Thus a decline recurs across scenes where the winner near the training
cameras differs.

The signs of the endpoints are less precisely determined than their
difference. Of the nine core arcs, the individual intervals exclude
zero on five near groups and eight far groups. The three Counter
near groups and Kitchen at $120\dg$ include zero, as does the far
group of Garden at $240\dg$.

The near-view ranking on Counter is sensitive to the angular cutoff.
All nine core means favor SH3 with a near cutoff of $10\dg$ or $15\dg$.
Widening it to $20\dg$ brings the Counter differences to
$-0.32$, $-0.62$ and $-0.15$\,dB. All nine far means favor diffuse
at cutoffs of $25\dg$, $30\dg$ and $35\dg$. The cutoffs summarize
the sampled paths. They do not mark a critical angle for SH.

The lower interval bound for $C$ remains positive on all 12 arcs
at block lengths 5, 10 and 20. Coverage is particularly uneven on
Counter at $120\dg$. Of 10,000 ten-view draws, 1,366 lack at least
one outer group. With 20-view blocks the lower bound falls to
0.06\,dB. Removing one entire capture pass can leave no far views
on two Counter arcs and one Kitchen arc. The camera path therefore
limits the precision of the comparison even with many images.

\begin{figure*}[t]
\centering
\includegraphics[width=\linewidth]{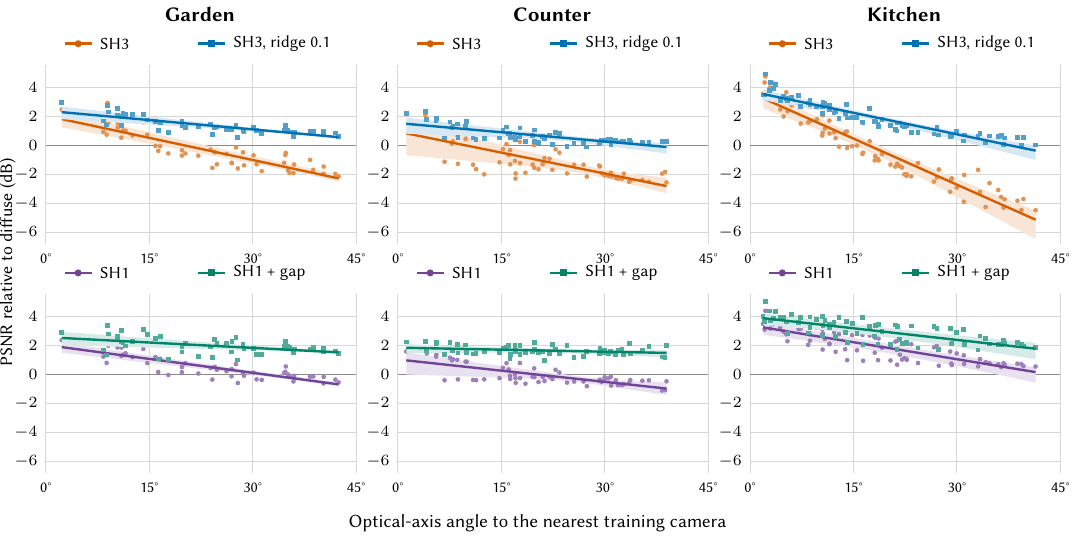}
\caption{Individual held-out photographs on the three original core arcs. Each point compares a texture
with diffuse on the same image. The upper row holds degree 3 fixed and adds ridge regularization.
The lower row holds degree 1 fixed and adds teacher targets. Lines summarize each series by a linear
fit over its observed angles. Shading gives pointwise 95\% intervals for the fitted mean from ten-view
blocks. A line crossing zero does not estimate a decision threshold.}
\Description{The reference degree-three series slopes down through zero. Ridge shifts the points
above zero at large angles. Supervised degree one has positive gains even at the far end on Kitchen.}
\label{fig:trends}
\end{figure*}

The negative association also appears without angular bins. Across the
nine core arcs, Spearman correlations of $d_i$ with $\theta$ range from
$-0.98$ to $-0.51$, and with the distance between camera centers
from $-0.96$ to $-0.64$. Figure~\ref{fig:trends} shows the individual
observations on the original core arcs. On Counter in particular,
photographs at similar angles can have quite different errors.
The negative association extends across the path without requiring
a monotonic change at every step.

\subsection{Regularization Can Keep SH Ahead of Diffuse}
\label{sec:regularization}

\begin{table*}[t]
\caption{PSNR relative to diffuse (dB) on the same photographs as Table~\ref{tab:within}, original core arcs.
The first ten rows give the original photo-only fit grid. Ridge and TV in this table act on degree 3 at $2048^2$.
The last three rows add gap supervision at the indicated degree, with the reference sparsity penalty.
No setting is reselected within a group.}
\label{tab:grid}
\centering\small
\begin{tabular*}{\linewidth}{@{\extracolsep{\fill}}l rrr rrr rrr@{}}
\toprule
&\multicolumn{3}{c}{Garden}&\multicolumn{3}{c}{Counter}&\multicolumn{3}{c}{Kitchen}\\
\cmidrule(lr){2-4}\cmidrule(lr){5-7}\cmidrule(l){8-10}
Fit & Near & Middle & Far & Near & Middle & Far & Near & Middle & Far\\
Views & 14 & 19 & 16 & 17 & 30 & 14 & 31 & 27 & 14\\
\midrule
Photo SH3 & $+1.34$ & $-0.71$ & $-1.45$ & $+0.21$ & $-1.20$ & $-2.22$ & $+2.07$ & $-1.48$ & $-3.49$ \\
Photo SH2 & $+1.36$ & $-0.47$ & $-1.08$ & $+0.50$ & $-0.59$ & $-1.11$ & $+2.62$ & $-0.01$ & $-1.39$ \\
Photo SH1 & $+1.60$ & $+0.30$ & $-0.14$ & $+0.67$ & $-0.15$ & $-0.57$ & $+2.83$ & $+1.54$ & $+0.77$ \\
SH3, $512^2$ & $+1.25$ & $-0.58$ & $-1.25$ & $+0.42$ & $-0.96$ & $-1.63$ & $+1.40$ & $-1.71$ & $-3.74$ \\
\midrule
SH3, ridge 0.1 & $+2.12$ & $+1.20$ & $+0.95$ & $+1.27$ & $+0.52$ & $+0.28$ & $+3.02$ & $+1.31$ & $+0.46$ \\
SH3, ridge 1 & $+0.61$ & $+0.38$ & $+0.30$ & $+0.49$ & $+0.27$ & $+0.20$ & $+1.14$ & $+0.63$ & $+0.39$ \\
SH3, ridge 10 & $+0.08$ & $+0.05$ & $+0.04$ & $+0.07$ & $+0.04$ & $+0.03$ & $+0.16$ & $+0.09$ & $+0.06$ \\
\midrule
SH3, TV 0.01 & $+1.87$ & $+0.32$ & $-0.21$ & $+1.05$ & $+0.01$ & $-0.43$ & $+2.10$ & $-0.99$ & $-2.98$ \\
SH3, TV 0.1 & $+1.66$ & $+0.56$ & $+0.23$ & $+0.85$ & $+0.27$ & $+0.03$ & $+1.93$ & $-0.11$ & $-1.70$ \\
SH3, TV 1 & $+1.50$ & $+0.88$ & $+0.81$ & $+0.50$ & $+0.28$ & $+0.17$ & $+1.95$ & $+1.16$ & $+0.62$ \\
\midrule
SH3 + gap & $+2.83$ & $+1.66$ & $+1.37$ & $+2.02$ & $+1.41$ & $+1.48$ & $+3.57$ & $+0.62$ & $-1.27$ \\
SH2 + gap & $+2.83$ & $+1.91$ & $+1.72$ & $+1.97$ & $+1.51$ & $+1.72$ & $+3.72$ & $+1.50$ & $+0.32$ \\
SH1 + gap & $+2.51$ & $+1.87$ & $+1.74$ & $+1.80$ & $+1.63$ & $+1.61$ & $+3.63$ & $+2.69$ & $+2.23$ \\
 
\bottomrule
\end{tabular*}
\end{table*}

On the three original core arcs, a common ridge weight of
0.1 changes the outcome at the far end (Table~\ref{tab:grid}).
SH3 now beats diffuse on 16 of 16 Garden views, 14 of 14 Counter
views and 14 of 14 Kitchen views. The mean margins are
0.95 [0.82, 1.10], 0.28 [0.18, 0.31] and 0.46 [0.11, 0.67]\,dB.
All three far means stay positive at the two alternative far cutoffs.
TV at weight 1 also beats diffuse on all 44 far views. Neither
penalty requires a teacher or extra work in the shader.

The decline persists after ridge regularization. With weight 0.1,
the near advantage still exceeds the far advantage
by 1.17 [0.89, 1.32], 0.99 [0.32, 1.52] and 2.57 [2.08, 3.04]\,dB.
The corresponding correlations with spatial distance are $-0.86$,
$-0.87$ and $-0.96$. Ridge improves the near and far ends together.
At weight 10, SH3 comes within 0.16\,dB of diffuse in every group.
A nearly flat difference can therefore mean that much of the
directional benefit has been lost.

Reducing the degree changes the far-view ranking less than the ridge
penalty. SH2 improves all three far means over the reference SH3 and
still trails diffuse on every far photograph. Degree one gains 0.77\,dB
over diffuse on Kitchen but
trails by 0.14 and 0.57\,dB on Garden and Counter. The Garden
interval spans zero [$-0.34$, $+0.10$]. Shrinking all bands at
degree three preserves a larger near advantage than either lower
degree on all three arcs.

The weaker ridge penalties give lower whole-arc means. Relative to
weight 0.1, weight 0.03
changes whole-arc PSNR by $-0.13$, $-0.29$ and $-0.39$\,dB, and weight
0.01 by $-0.65$, $-0.83$ and $-1.09$\,dB, with all six intervals below
zero. Adding ridge 0.1 at degree one gives $-0.46$ [$-0.58$, $-0.36$],
$-0.19$ [$-0.39$, $-0.01$] and $-0.17$ [$-0.62$, $+0.27$]\,dB relative to
ridge 0.1 at degree three. On Kitchen it also trails photo SH1 by
0.23\,dB, with an interval spanning zero. Weight 0.1 gives the highest
mean PSNR among the tested ridge weights, and the degree-one fit at that
weight gives no further improvement.

On the three interleaved captures, photo SH3 beats diffuse by
2.8--4.6\,dB in mean PSNR (Table~\ref{tab:reversal}) and beats photo SH1
on 88 of the 89 test photographs.
Reducing degree three to two costs 0.25, 0.42 and 0.41\,dB.
Reducing it to one costs 0.74, 1.11 and 1.26\,dB.
On the original arcs degree one leads the reference SH3
(Table~\ref{tab:reversal}). The protocols differ in photo count and
geometry, and ridge fits are available only on the original arcs. On
every far view of those arcs the order by PSNR is SH1 + gap, SH3 with
ridge 0.1, diffuse, then reference photo SH3.

\subsection{Surface Coverage and Angular Support}
\label{sec:failure}

To test whether the reversal is driven by unseen surface regions, we mark
each cell of the $2048^2$ coefficient grid that contains at least one
covered training pixel on the original arc. Only 0.2\%, 1.7\% and 0.3\% of
covered test pixels fall on unmarked cells on Garden, Counter and Kitchen.
On marked cells alone, the near/far differences of photo SH3 relative
to diffuse are $+1.37/-1.44$, $+0.20/-2.39$ and $+2.09/-3.60$\,dB.
The median separation from the nearest observed local viewing direction
at a marked cell is about $19\dg$, $30\dg$ and $20\dg$.

The reversal also appears on meshes reconstructed from all photographs.
The corresponding near/far differences over each mesh's own coverage
are $+1.08/-1.00$, $+0.22/-2.27$ and $+1.96/-3.26$\,dB. Held-out
views contribute to this alternative geometry, and the two meshes
cover different pixels. The ranking therefore applies within each
reconstruction, where both fits use the same set of pixels.

\begin{figure*}[t]
\centering
\includegraphics[width=.95\linewidth]{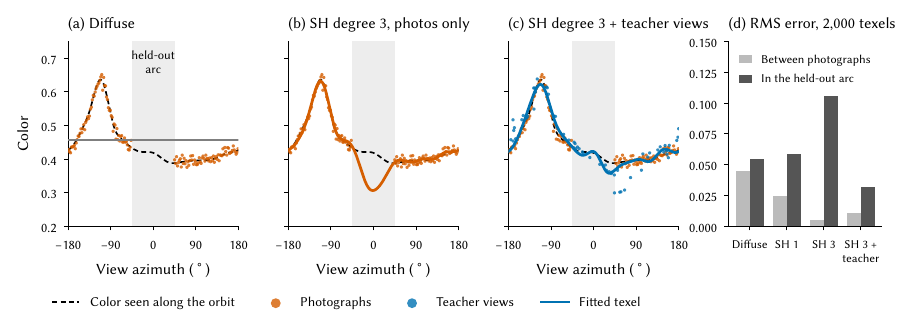}
\caption{A single simulated texel illustrates why excluding unseen cells can leave substantial errors.
The observations sample an orbit every $2\dg$ except in a $90\dg$ sector. The signal includes a weak
highlight and a smooth deviation of RMS 0.04. The diffuse fit misses the highlight. SH3 follows it
but makes a large excursion in the gap. Sixty targets around the orbit with independent RMS error
0.025 constrain the fit. Panels (a)--(c) show the median of 101 draws by photo-only gap error.
Panel (d) summarizes 2,000 simulated texels, half with additional occlusion.}
\Description{The orange curve dips well below the reference in the missing sector. The supervised
blue curve follows the reference more closely. The highest photo-only gap error occurs at degree three.}
\label{fig:mechanism}
\end{figure*}

The simulated texel in Figure~\ref{fig:mechanism} shows how a combination
of basis functions can have small values at the observed directions and
large values in the gap. The photographs then constrain the amplitude
of that combination only weakly.

To locate poorly supported directions without looking at test colors,
we approximate each cell by a ridge regression on the 16 real SH basis
functions through degree~3, including the constant. Each training photograph
that sees the cell contributes one sample at its mean reflected direction.
With basis vector $\vect y$, training directions $\vect r_j$ and test
direction $\vect r$, define
\begin{equation}
\begin{aligned}
G &= \sum_j \vect y(\vect r_j)\vect y(\vect r_j)^\top,\\
h(\vect r)&=\vect y(\vect r)^\top(G+0.01 I)^{-1}\vect y(\vect r).
\end{aligned}
\label{eq:leverage}
\end{equation}
Under independent Gaussian noise of equal variance and an isotropic Gaussian
prior with relative precision 0.01, $h$ is the posterior variance of the fitted
signal in units of noise variance. Many similar directions can contribute
little information about a different direction. The diagnostic captures this
distinction without using target colors. The 0.01 here regularizes
the inverse in this diagnostic. The 0.1 used for fitting in
Table~\ref{tab:grid} weights a penalty in a different optimization
problem with a separate diffuse texture and shared samples.

\begin{table}[t]
  \caption{Angular support on the original arcs. We sample 20,000 covered pixels per test view and retain those on cells seen in training. The percentages and medians use these retained samples. The last rows give photo SH3 minus diffuse (dB) in the lowest and highest fifths of photo SH3 leverage.}
  \label{tab:conditioning}
  \centering\footnotesize\setlength{\tabcolsep}{3.5pt}
  \begin{tabular}{@{}lccc@{}}
    \toprule
    & Garden & Counter & Kitchen \\
    \midrule
    Photos per cell (median) & 32 & 38 & 120 \\
    $h$, degree 3 (median) & 4.0 & 10.0 & 2.6 \\
    $h > 1$, degree 3 & 79.7\% & 87.0\% & 72.9\% \\
    $h > 1$, SH3 + gap & 10.9\% & 16.8\% & 9.5\% \\
    $h > 1$, degree 1 & 24.4\% & 29.4\% & 7.4\% \\
    \midrule
    SH3 vs.\ diffuse, lowest $h$ & $+2.40$ & $+0.12$ & $+3.46$ \\
    SH3 vs.\ diffuse, highest $h$ & $-2.31$ & $-1.84$ & $-2.85$ \\
    \bottomrule
  \end{tabular}
\end{table}

Kitchen has a median of 120 photographic observations per sampled cell,
yet 72.9\% of its samples on seen cells have $h>1$
(Table~\ref{tab:conditioning}). In the lowest-leverage fifth, photo SH3
leads diffuse by 2.40\,dB on Garden and 3.46\,dB on Kitchen. Counter's
0.12\,dB difference has an interval spanning zero. In the highest fifth
photo SH3 trails diffuse on all three scenes by 1.84--2.85\,dB. For these
groups we pool squared errors from the 8-bit evaluation images before
taking the logarithm.

\begin{table}[t]
\caption{Difference between high- and low-leverage pixels in the PSNR advantage of
photo SH3 over diffuse. We split each local angle bin at its median leverage
within each view. Entries give pooled differences in dB and 95\% intervals.}
\label{tab:local}
\centering\footnotesize
\setlength{\tabcolsep}{3pt}
\begin{tabular*}{\linewidth}{@{\extracolsep{\fill}}lrrr@{}}
\toprule
Local angle & Garden & Counter & Kitchen\\
\midrule
$\leq10\dg$ & $-1.37$ & $+0.25$ & $-0.76$\\
& $[-1.77,-0.99]$ & $[-0.15,+0.67]$ & $[-1.57,-0.31]$\\
$10$--$20\dg$ & $-1.49$ & $+0.30$ & $-1.56$\\
& $[-2.05,-0.99]$ & $[-0.22,+1.24]$ & $[-2.49,-1.02]$\\
$20$--$30\dg$ & $-2.19$ & $+0.47$ & $-1.45$\\
& $[-2.95,-1.37]$ & $[-0.12,+0.89]$ & $[-2.53,-0.75]$\\
Above $30\dg$ & $-1.47$ & $-0.27$ & $+0.73$\\
& $[-2.47,-0.64]$ & $[-1.15,+0.32]$ & $[-0.16,+1.35]$\\
\bottomrule
\end{tabular*}
\end{table}

Here the local angle compares the query's reflected direction with
the closest mean reflected direction observed at that cell. The bins
include their upper endpoints. This angle differs from the
camera-level angle $\theta$. Both poor local coverage and high
leverage could simply identify rays far from every observation.
We therefore compare leverage halves within each view and each
$10\dg$ local angle bin (Table~\ref{tab:local}). On Garden and
Kitchen, high leverage accompanies an additional loss of
0.76--2.19\,dB in each bin below $30\dg$. Every corresponding
interval on Counter spans zero. Even within bins the median angles
of the two halves differ by 1.13--2.95\dg{} below $30\dg$.
This association gives a reason to inspect high-leverage regions
on a proposed path, with no universal threshold for switching fits.

Adding the gap directions reduces the fraction with $h>1$ to 9.5--16.8\%.
Each new observation adds a positive semidefinite term to $G$, so leverage
can only decrease or stay constant, even if the teacher supplies the
wrong color. We score the fitted texture on held-out photographs to test
whether adding those targets improves the rendered colors.

We use a \emph{gloss mask} to estimate where view dependence is strong.
For each test camera we render the interleaved teacher twice, with full SH
and with only its constant band, and mark pixels where the mean absolute
RGB difference reaches 0.1. Because the auxiliary
teacher has seen many of the arc photographs, we use this mask only for
retrospective analysis, never to fit or select a texture.

The mask contains 5.2\%, 8.1\% and 3.3\% of covered pixels. Inside it, photo
SH3 leads diffuse by 3.12, 0.59 and 2.69\,dB, respectively, with an interval
including zero on Counter. Outside, it trails by 0.81, 1.32 and 0.56\,dB.
On the far photographs alone, the outside-mask differences fall
to $-1.61$, $-2.61$ and $-3.64$\,dB. Inside, the corresponding
differences are $+0.90$, $-0.62$ and $-0.29$\,dB.
The auxiliary teacher can also respond to parallax, exposure and
registration errors. Across all three scenes the largest share of the
image, where the teacher estimates weak view dependence, favors diffuse
(Supplement~S3.1).

\subsection{The Gain from Supervising Missing Directions}
\label{sec:fix}

\begin{table*}[t]
\caption{Gap-supervised SH (first method) minus photo-only SH on the original core arcs.
Entries give mean paired PSNR differences in dB, 95\% intervals and wins over the number of views.
The first two rows match the degree. The fit grid selects among the ten photo-only rows of
Table~\ref{tab:grid}. The expanded comparison includes 14 fades and two additional fits.
Each setting is selected once by whole-arc test PSNR and held fixed in these intervals, including for the far group.}
\label{tab:main}
\centering\footnotesize
\setlength{\tabcolsep}{2.4pt}
\begin{tabular*}{\linewidth}{@{\extracolsep{\fill}}ll rr rr rr@{}}
\toprule
& & \multicolumn{2}{c}{Garden} & \multicolumn{2}{c}{Counter} & \multicolumn{2}{c}{Kitchen}\\
\cmidrule(lr){3-4}\cmidrule(lr){5-6}\cmidrule(l){7-8}
Gap vs. photo & Views & Difference [95\%] & Wins & Difference [95\%] & Wins & Difference [95\%] & Wins\\
\midrule
SH1 vs. SH1 & All & $+1.48\,[+1.40, +1.56]$ & 49/49 & $+1.69\,[+1.36, +1.98]$ & 61/61 & $+1.06\,[+0.89, +1.24]$ & 72/72 \\
SH3 vs. SH3 & All & $+2.27\,[+2.16, +2.36]$ & 49/49 & $+2.64\,[+2.12, +3.18]$ & 61/61 & $+1.86\,[+1.65, +2.08]$ & 72/72 \\
\midrule
SH1 vs. fit grid & All & $+0.62\,[+0.56, +0.69]$ & 44/49 & $+1.00\,[+0.74, +1.25]$ & 58/61 & $+1.06\,[+0.89, +1.24]$ & 72/72 \\
SH1 vs. expanded & All & $+0.62\,[+0.56, +0.69]$ & 44/49 & $+1.00\,[+0.74, +1.25]$ & 58/61 & $+0.98\,[+0.85, +1.10]$ & 72/72 \\
SH2 vs. expanded & All & $+0.73\,[+0.59, +0.86]$ & 49/49 & $+1.01\,[+0.80, +1.24]$ & 61/61 & $+0.21\,[-0.22, +0.64]$ & 44/72 \\
SH3 vs. expanded & All & $+0.52\,[+0.33, +0.72]$ & 47/49 & $+0.92\,[+0.73, +1.09]$ & 61/61 & $-0.50\,[-1.30, +0.27]$ & 28/72 \\
\midrule
SH1 vs. expanded & Far & $+0.79\,[+0.74, +0.83]$ & 16/16 & $+1.33\,[+1.12, +1.43]$ & 14/14 & $+1.15\,[+1.03, +1.28]$ & 14/14 \\
SH2 vs. expanded & Far & $+0.76\,[+0.64, +0.89]$ & 16/16 & $+1.44\,[+1.13, +1.56]$ & 14/14 & $-0.76\,[-1.15, -0.25]$ & 2/14 \\
SH3 vs. expanded & Far & $+0.42\,[+0.27, +0.61]$ & 16/16 & $+1.20\,[+0.85, +1.34]$ & 14/14 & $-2.35\,[-3.32, -1.25]$ & 0/14 \\
 
\bottomrule
\end{tabular*}
\end{table*}

At a fixed degree of one, adding gap views raises mean PSNR by 1.48,
1.69 and 1.06\,dB
on the three original arcs (Table~\ref{tab:main}). Every one of
the 182 held-out photographs improves in the reference run. The
corresponding gains at SH3 are larger, starting from lower means.
Averaging the matched SH1 gains over three patch-sampling seeds gives
1.49, 1.70 and 1.05\,dB. The spans of the three seed means are just
0.019, 0.021 and 0.028\,dB. These repeat fits vary the patch sequence
while keeping the teacher and its rendered targets fixed.

In the photo-only fit grid, ridge 0.1 has the highest mean PSNR on Garden
and Counter, and photo SH1 leads on Kitchen at 21.869\,dB.
Allowing display fades leaves the first two choices
unchanged and raises the Kitchen comparator to 21.949\,dB with SH1
and $s=60\dg$. Against these expanded choices SH1 + gap gains
0.625, 1.002 and 0.980\,dB. It wins on 174 of 182 views, including
all 44 far views. At the far end the gains reach 0.79, 1.33 and
1.15\,dB. On Garden and Counter the comparison changes both degree and
supervision. Adding teacher targets to the ridge fit itself remains
untested.

The choice of baseline on Kitchen varies across bootstrap draws. The
faded SH1 setting wins 74.9\% of ten-view block resamples and ridge 0.1
wins 24.8\%. Repeating the selection in
each draw changes the Kitchen interval for the SH1 margin from
[0.85, 1.10] to [0.68, 1.10]\,dB. All three whole-arc intervals
remain positive after reselection at block lengths 5, 10 and 20
(Supplement~S2.3 lists the fades and reselected intervals).

With the same teacher at degree three, SH3 leads the expanded photo-only
choices by 0.52 and 0.92\,dB on Garden and
Counter but trails by 0.50\,dB on Kitchen. The Kitchen interval
includes zero over the full arc. SH3 trails the selected baseline on all
14 far Kitchen views, with a mean deficit of 2.35\,dB.

Across six additional sector positions, we fit SH3 with one seed. The
gain over photo SH3 ranges from 1.53 to 3.42\,dB and holds on 343 of the
344 additional views.
The exception is Counter image DSCF5900 in the $120\dg$ arc ($-0.19$\,dB). Across all nine arcs,
SH3 + gap also exceeds diffuse by 0.96--3.03\,dB in the whole-arc means.
Only the original arcs have the full degree and regularizer comparisons.

The gap-supervision gain persists on cells observed during training.
With the 8-bit evaluation images on the original arcs, adding gap views
to SH3 gains 2.23, 2.52 and 1.79\,dB on marked cells alone, compared
with 2.25, 2.62 and 1.84\,dB on all covered pixels. Every view still
improves after excluding unmarked cells.

\subsection{Which Properties of the Teacher Views Matter?}
\label{sec:coverage}

\begin{table*}[t]
  \caption{Controls on the three original arcs, with the paired differences and win counts of Table~\ref{tab:main}. SH fits use degree~3. Narrow and wide weights use $\sigma=2$ and $100$ on identical gap cameras. Both retain opacity weighting. Rows with a fade use a $30\dg$ display fade. Diffuse targets are the photo-only diffuse texture rendered at the gap cameras.}
  \label{tab:coverage}
  \centering\small\setlength{\tabcolsep}{3.6pt}
  \begin{tabular}{@{}lccc@{}}
    \toprule
    Comparison & Garden & Counter & Kitchen \\
    \midrule
    \multicolumn{4}{@{}l}{\emph{Where the views are}} \\
    SH3 + near vs.\ photo SH3 & $+1.27$ [$+1.17$, $+1.39$], 49/49 & $+0.61$ [$+0.51$, $+0.72$], 61/61 & $+0.37$ [$+0.20$, $+0.53$], 65/72 \\
    SH3 + gap vs.\ SH3 + near & $+1.00$ [$+0.85$, $+1.13$], 48/49 & $+2.02$ [$+1.52$, $+2.54$], 61/61 & $+1.49$ [$+1.26$, $+1.73$], 72/72 \\
    \midrule
    \multicolumn{4}{@{}l}{\emph{How the views are chosen}} \\
    Sphere-band vs.\ gap views & $+0.03$ [$-0.01$, $+0.07$], 33/49 & $+0.24$ [$+0.12$, $+0.38$], 50/61 & $+0.23$ [$-0.02$, $+0.48$], 43/72 \\
    Random vs.\ planned, same band & $+0.07$ [$-0.02$, $+0.15$], 32/49 & $-0.12$ [$-0.22$, $+0.01$], 15/61 & $+0.12$ [$-0.02$, $+0.26$], 50/72 \\
    Random sphere-band views vs.\ SH3 + gap & $+0.10$ [$+0.04$, $+0.15$], 39/49 & $+0.12$ [$-0.04$, $+0.31$], 31/61 & $+0.35$ [$+0.06$, $+0.64$], 52/72 \\
    \midrule
    \multicolumn{4}{@{}l}{\emph{What the teacher supplies}} \\
    Teacher band 0 vs.\ full SH & $+0.11$ [$+0.01$, $+0.22$], 34/49 & $-0.17$ [$-0.26$, $-0.09$], 9/61 & $-0.24$ [$-0.49$, $+0.01$], 26/72 \\
    Narrow vs.\ wide distance weight & $-0.22$ [$-0.25$, $-0.18$], 1/49 & $-1.29$ [$-1.70$, $-0.90$], 0/61 & $-0.56$ [$-0.66$, $-0.45$], 1/72 \\
    \midrule
    \multicolumn{4}{@{}l}{\emph{Which representation is supervised}} \\
    Diffuse + gap vs.\ diffuse & $+0.47$ [$+0.43$, $+0.50$], 49/49 & $+0.92$ [$+0.73$, $+1.08$], 61/61 & $+0.60$ [$+0.49$, $+0.71$], 72/72 \\
    Neural + gap vs.\ photo neural & $+1.58$ [$+1.42$, $+1.76$], 49/49 & $+1.29$ [$+1.07$, $+1.49$], 61/61 & $-0.18$ [$-0.58$, $+0.21$], 34/72 \\
    \midrule
    \multicolumn{4}{@{}l}{\emph{Coverage without a teacher}} \\
    Fade vs.\ photo SH3 & $+0.63$ [$+0.51$, $+0.72$], 49/49 & $+0.64$ [$+0.41$, $+0.84$], 61/61 & $+1.09$ [$+0.59$, $+1.65$], 70/72 \\
    SH3 + gap vs.\ faded SH3 & $+1.64$ [$+1.56$, $+1.74$], 49/49 & $+2.00$ [$+1.57$, $+2.48$], 61/61 & $+0.77$ [$+0.36$, $+1.11$], 59/72 \\
    SH3 + diffuse targets vs.\ photo SH3 & $+1.03$ [$+0.86$, $+1.16$], 45/49 & $+1.21$ [$+0.70$, $+1.71$], 55/61 & $+0.54$ [$-0.21$, $+1.27$], 47/72 \\
    SH3 + diffuse targets vs.\ faded SH3 & $+0.41$ [$+0.33$, $+0.46$], 41/49 & $+0.58$ [$+0.22$, $+0.98$], 54/61 & $-0.56$ [$-0.98$, $-0.13$], 23/72 \\
    Teacher band 0 vs.\ diffuse targets & $+1.35$ [$+1.26$, $+1.44$], 49/49 & $+1.25$ [$+1.11$, $+1.39$], 61/61 & $+1.09$ [$+0.73$, $+1.45$], 70/72 \\
    \bottomrule
  \end{tabular}
\end{table*}

Near views improve SH3 by 1.27, 0.61 and 0.37\,dB over photographs alone.
Gap views add a further 1.00, 2.02 and 1.49\,dB (Table~\ref{tab:coverage}).
Changing the camera set alone, with the loss width held at $\sigma=2$,
gains 0.79, 0.73 and 0.92\,dB. At those gap cameras, relaxing the
distance weighting adds 0.22, 1.29 and 0.56\,dB. On Counter the median gap
camera inside the sector is 8.8 spacings from a photograph. At that distance,
Equation~\eqref{eq:confidence} with $\sigma=2$ assigns even an opaque ray
very little weight.

Greedy selection from the spherical-band pool places 77, 95 and 85 cameras
in the missing sector. Both selections draw from a pool that includes
cameras aimed at poorly covered points. In one random draw of 300
candidates per scene, mean PSNR changes relative to greedy selection by
$+0.07$, $-0.12$ and $+0.12$\,dB.
All three intervals include zero. On Counter, greedy
selection raises the fraction of sampled points seen in at least eight direction
bins from 35.4\% to 53.3\%. The planner improves this coverage count
on every scene, with no consistent advantage in held-out PSNR.

A supervised fit changes the loss on virtual patches and the number of real
patches. Applying the teacher's combination of absolute error and SSIM
to the real patches changes supervised
SH3 PSNR by $-0.03$, $+0.01$ and $+0.28$\,dB. Both versions draw
16 real and 16 virtual patches per step. The gain over photo SH3
survives matching the two source losses, even though the real-image
budget remains half that of photo-only training.

To isolate the role of the teacher's explicit directional color, we render
the same gap cameras after truncating its SH to band zero. Each primitive
has a single color, although visibility,
projected footprint and blending still vary with the camera. Relative
to the full teacher, student PSNR changes by $+0.11$, $-0.17$ and
$-0.24$\,dB. The student retains a 1.6--2.5\,dB lead over photo SH3.

On Counter, downweighting distant targets at these same cameras
costs 1.29\,dB, compared with 0.17\,dB for removing explicit
directional color. The absolute effect of changing the weights is
also larger on Garden and Kitchen (Table~\ref{tab:coverage}). The
band-zero control leaves open how much of the student's directional
variation comes from each source. It does establish that most of the
gain persists when the teacher supplies a single color per primitive.
The photographs still record changes in appearance near the capture,
and the extra views constrain predictions in the gap.

Gap views improve the base color even when the texture has no directional
coefficients. The diffuse texture gains 0.47, 0.92 and 0.60\,dB, and the gains for SH3
exceed those for diffuse by 1.80, 1.72 and 1.26\,dB, respectively.
This difference in gains is positive on each of the 182 photographs.
At degree~1 it averages 1.01, 0.77 and 0.46\,dB. Fading the photo-only
directional term in poorly sampled directions recovers
0.63--1.09\,dB but leaves a 0.77--2.00\,dB deficit relative to SH3 + gap.
The larger gain on SH3 suggests a further benefit from constraining the
directional residual in poorly sampled directions.

To test a zero-residual constraint, we render the frozen photo-only diffuse
texture at the same gap cameras and give every covered pixel unit weight.
Like the virtual samples of \citet{palma2013surface},
these targets bias the SH residual toward zero in the gap.
Compared with the $30\dg$ display fade, fitting SH3 to these targets
changes mean PSNR by $+0.41$, $+0.58$ and $-0.56$\,dB on Garden,
Counter and Kitchen, respectively (Table~\ref{tab:coverage}). At degree
one, the two controls differ by at most 0.14\,dB in mean PSNR. At degree
three, the diffuse-target fit trails SH3 with ridge 0.1 on every test
photograph, with mean deficits of 0.72, 0.50 and 1.69\,dB.
With the same gap cameras, the teacher-supervised SH3 fit leads the
diffuse-target SH3 fit by 1.24, 1.42 and 1.33\,dB in mean PSNR. At degree
one, the margins are 0.93, 1.44 and 1.64\,dB, with higher PSNR on
all 182 photographs. Removing the teacher's directional SH bands still
yields mean gains of 1.35, 1.25 and 1.09\,dB at degree three over the
diffuse-target fit, with higher PSNR on 180 of the 182 photographs.
Biasing the residual toward zero with the frozen diffuse colors falls
short of the teacher's gains.

\subsection{When the Teacher Is Unreliable}
\label{sec:reliability}

\begin{table}[t]
\caption{Synthetic sector, mean PSNR in dB. Student rows average three
seeds on ten test photographs. The corrupted teachers are scored once.
Differences use unrounded scores.}
\label{tab:synthetic-arc}
\centering\small
\begin{tabular*}{\linewidth}{@{\extracolsep{\fill}}lrrr@{}}
\toprule
Teacher error & None & Mild & Strong\\
\midrule
Diffuse & 24.99 & 24.99 & 24.99\\
Photo SH3 & 20.91 & 20.91 & 20.91\\
Teacher & -- & 26.26 & 20.61\\
SH3 + near & 26.41 & 24.47 & 22.25\\
SH3 + gap & 28.25 & 24.45 & 21.19\\
\midrule
Near minus diffuse & $+1.43$ & $-0.52$ & $-2.74$\\
Gap minus diffuse & $+3.27$ & $-0.54$ & $-3.80$\\
Gap minus near & $+1.84$ & $-0.02$ & $-1.06$\\
\bottomrule
\end{tabular*}
\end{table}

\begin{figure}[t]
  \centering
  \hdr{.25}{Ground truth}\hdr{.25}{2DGS teacher}\hdr{.25}{Photo SH3}\hdr{.25}{SH3 + gap}\par
  \includegraphics[width=\columnwidth,trim=0 0 0 9.7bp,clip]{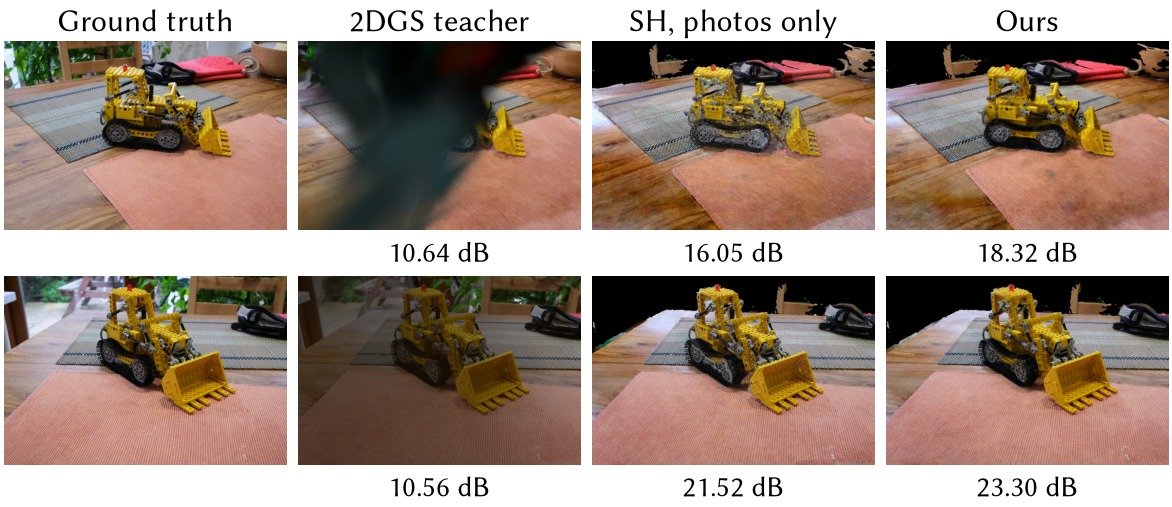}
  \caption{Two held-out Kitchen views with severe teacher artifacts. The
  texture fitted to this teacher's virtual views does not reproduce the dark
  shapes. The student still misses detail on the table.}
  \Description{Two views of a toy bulldozer show a large dark patch or veil
  in the teacher image and a visible table in both textured renders.}
  \label{fig:failure}
\end{figure}

\begin{table*}[t]
  \caption{PSNR change in dB from lowering the supervised SH degree. Interleaved fits use near views and arc fits use gap views. G, C and K denote Garden, Counter and Kitchen. The near groups contain 5, 13 and 18 views and the far groups 16, 14 and 14. Memory counts only the $2048^2$ SH coefficients, one byte per value before packing and mipmaps.}
  \label{tab:degree}
  \centering\small\setlength{\tabcolsep}{4pt}
  \begin{tabular}{@{}lccccccccccccc@{}}
    \toprule
    & SH & \multicolumn{3}{c}{Interleaved} & \multicolumn{3}{c}{Arc, $\theta<10\dg$} & \multicolumn{3}{c}{Arc, all views} & \multicolumn{3}{c}{Arc, $\theta\geq30\dg$} \\
    \cmidrule(lr){3-5} \cmidrule(lr){6-8} \cmidrule(lr){9-11} \cmidrule(l){12-14}
    Degree & memory & G & C & K & G & C & K & G & C & K & G & C & K \\
    \midrule
    3 & 189\,MB & \multicolumn{12}{c}{reference} \\
    2 & 101\,MB & $-0.27$ & $-0.45$ & $-0.42$ & $-0.13$ & $-0.14$ & $+0.04$ & $+0.21$ & $+0.09$ & $+0.71$ & $+0.34$ & $+0.24$ & $+1.59$ \\
    1 & 38\,MB & $-0.86$ & $-1.21$ & $-1.44$ & $-0.46$ & $-0.42$ & $-0.38$ & $+0.10$ & $+0.08$ & $+1.48$ & $+0.37$ & $+0.13$ & $+3.50$ \\
    \bottomrule
  \end{tabular}
\end{table*}

In the synthetic scene, we start with exact colors at every virtual camera
and introduce blur, smooth noise, displaced highlights and fading coverage.
The corruption increases with distance from the training photographs.
The two policies use their respective numbers of views (159 near and
109 gap) and weights throughout. With an exact teacher,
the gap policy leads the near policy by 1.84\,dB
(Table~\ref{tab:synthetic-arc}). Strong teacher error reverses this ranking.
The gap policy trails the near policy by 1.06\,dB and loses on nine of
ten views in each run. Both policies still exceed the mean PSNR of
photo SH3 (20.91\,dB).

The student can trail diffuse even when the teacher beats it on average.
With mild corruption the teacher still leads diffuse by 1.28\,dB, yet both
students trail it in every seed mean. Under strong corruption the gap student
falls 3.80\,dB below diffuse. Across the three error levels its wins
against diffuse fall from ten to three to zero of the ten views in
each run.

On Kitchen, some errors in the first 2DGS teacher obscure the foreground
with floating structures or a dark veil (Figure~\ref{fig:failure}). The
teacher scores 6--15\,dB on 16 of the 72 photographs. A second teacher
trained with another seed avoids those failures and gains 3.05\,dB on the
arc. Its SH3 student gains
only 0.37\,dB [0.29, 0.44] over the first student. A floating structure can
project to a different mesh location in each view. Other observations of
those locations may dilute the error. Section~\ref{sec:glossy} describes
an instance where a teacher artifact does reach the texture.

\begin{table}[t]
\caption{Kitchen with identical virtual cameras. The first pair of
columns scores each teacher, the second its SH3 student. The last
column compares the far student mean with diffuse. All values are in dB.}
\label{tab:kitchenteachers}
\centering\footnotesize\setlength{\tabcolsep}{2.4pt}
\begin{tabular*}{\linewidth}{@{\extracolsep{\fill}}lrrrrr@{}}
\toprule
&\multicolumn{2}{c}{Teacher}&\multicolumn{2}{c}{Student}&Far vs.\\
\cmidrule(lr){2-3}\cmidrule(lr){4-5}
Source & All & Far & All & Far & diffuse\\
\midrule
2DGS, first &20.17&14.71&21.45&18.22&$-1.27$\\
2DGS, second &23.22&20.19&21.82&18.69&$-0.80$\\
3DGS &24.50&22.06&22.44&19.79&$+0.29$\\
\bottomrule
\end{tabular*}
\end{table}

Keeping the gap cameras fixed and substituting a 3DGS teacher changes student
PSNR by $+0.14$, $+0.23$ and $+0.99$\,dB on Garden, Counter and
Kitchen. On the far Kitchen views the 3DGS student gains 1.56\,dB
over the original SH3 student, enough to bring it above diffuse
(Table~\ref{tab:kitchenteachers}). Far-view SSIM rises from 0.691 to
0.721 and LPIPS falls from 0.245 to 0.223. The degree comparison
uses the first 2DGS teacher only. With that teacher, reducing the
degree to one raises the far mean to 21.72\,dB, a larger gain than
either substitution at SH3. Diffuse scores 19.49\,dB on these views.

\subsection{Choosing the Degree and Resolution}
\label{sec:degree}

With gap supervision, the PSNR difference between degrees depends on the
viewing direction (Table~\ref{tab:degree}). Compared with SH3, SH1 costs
0.38--0.46\,dB on the original arc views within $10\dg$ of the photographs
and gains 0.13--3.50\,dB at $30\dg$ or more. The interleaved test, where
both fits use near views, favors SH3 by 0.86--1.44\,dB. The degree analysis
uses the narrower near group to describe the immediate neighborhood of the
photographs. Its smallest group contains just five views.

SH2 stays within 0.14\,dB of SH3 at the near end of each arc. In
whole-arc mean PSNR, SH2 leads SH1 by 0.10\,dB on Garden and by only
0.01\,dB on Counter. On Kitchen, SH1 leads SH2 by 0.77\,dB. SH1
uses a fifth as many directional coefficients as SH3. The glossy
comparison covers only SH1 and SH3.

On the far views, the paired SH1 minus SH2 differences are
$+0.02$ [$-0.07$, $+0.12$], $-0.11$ [$-0.17$, $+0.02$] and
$+1.91$ [$+1.42$, $+2.29$]\,dB. Only Kitchen separates these
two degrees clearly. We have no lower-degree fits with the replacement
teachers, so this ranking applies to the reference teacher.

The benefit of gap views persists at lower directional resolution.
Fitting SH3 at $512^2$ with the same diffuse grid changes SH3 + gap by
$-0.17$, $+0.08$ and $-0.49$\,dB relative
to $2048^2$. At the lower resolution, adding gap views improves on
photo SH3 at that resolution by 2.01, 2.40 and 1.80\,dB. The near and
far groups also retain opposite signs on each original arc at $512^2$
(Table~S15 in Supplement~S5). Both the reversal and the supervision gain persist with
one sixteenth as many directional texels.

\subsection{How Other Representations Compare}
\label{sec:baselines}

\begin{table*}[t]
  \caption{Original arcs, seed~0. PSNR (dB) and SSIM use mesh coverage. LPIPS uses the full frame with missing pixels black in both images. Bold marks the best displayed diffuse or SH fit in each column. The final groups give external comparisons and the teacher. REFRAME refines geometry and its specular branch became inactive on Counter.}
  \label{tab:extrap}
  \centering\small\setlength{\tabcolsep}{5pt}
  \begin{tabular}{@{}lccccccccc@{}}
    \toprule
    & \multicolumn{3}{c}{Garden (49 views)} & \multicolumn{3}{c}{Counter (61 views)} & \multicolumn{3}{c}{Kitchen (72 views)} \\
    \cmidrule(lr){2-4} \cmidrule(lr){5-7} \cmidrule(l){8-10}
    Method & PSNR$\uparrow$ & SSIM$\uparrow$ & LPIPS$\downarrow$ & PSNR$\uparrow$ & SSIM$\uparrow$ & LPIPS$\downarrow$ & PSNR$\uparrow$ & SSIM$\uparrow$ & LPIPS$\downarrow$ \\
    \midrule
    Diffuse & 19.90 & 0.586 & 0.225 & 17.58 & 0.574 & 0.320 & 19.93 & 0.686 & 0.247 \\
    Photo SH3 & 19.54 & 0.571 & 0.250 & 16.53 & 0.460 & 0.383 & 19.59 & 0.695 & 0.246 \\
    SH3 + near & 20.80 & 0.597 & 0.252 & 17.15 & 0.480 & 0.376 & 19.96 & 0.693 & 0.255 \\
    SH3 + gap & 21.80 & 0.628 & 0.231 & 19.17 & 0.594 & 0.317 & 21.45 & 0.753 & 0.211 \\
    \midrule
    Diffuse + gap & 20.37 & 0.603 & 0.234 & 18.50 & 0.623 & 0.307 & 20.53 & 0.720 & 0.227 \\
    Photo SH1 & 20.43 & 0.616 & 0.215 & 17.56 & 0.549 & 0.326 & 21.87 & 0.742 & 0.209 \\
    Photo SH3, ridge 0.1 & 21.28 & 0.619 & \textbf{0.206} & 18.25 & 0.572 & 0.317 & 21.81 & 0.744 & 0.201 \\
    SH2 + gap & \textbf{22.01} & 0.635 & 0.225 & \textbf{19.26} & 0.616 & 0.303 & 22.16 & 0.776 & \textbf{0.193} \\
    SH1 + gap & 21.91 & \textbf{0.636} & 0.224 & 19.25 & \textbf{0.629} & \textbf{0.298} & \textbf{22.93} & \textbf{0.778} & 0.195 \\
    \midrule
    ULR & 21.68 & 0.690 & 0.194 & 18.57 & 0.642 & 0.278 & 23.13 & 0.815 & 0.169 \\
    Photo neural texture & 20.47 & 0.601 & 0.206 & 18.02 & 0.574 & 0.311 & 22.35 & 0.739 & 0.201 \\
    Neural texture + gap & 22.05 & 0.651 & 0.206 & 19.31 & 0.652 & 0.289 & 22.18 & 0.799 & 0.188 \\
    REFRAME & 22.23 & 0.678 & 0.171 & 19.55 & 0.688 & 0.248 & 21.83 & 0.792 & 0.193 \\
    \midrule
    \emph{2DGS teacher} & \emph{22.79} & \emph{0.690} & \emph{0.166} & \emph{20.27} & \emph{0.698} & \emph{0.257} & \emph{20.17} & \emph{0.768} & \emph{0.227} \\
    \bottomrule
  \end{tabular}
\end{table*}

Table~\ref{tab:extrap} separates the fixed textures from renderers with
different run-time inputs or geometry. ULR blends photographs at the query
view. It leads SH3 + gap by 1.69\,dB on Kitchen and is close to SH1 + gap
there. On Counter, SH3 + gap leads ULR by 0.60\,dB. The Garden difference
of 0.13\,dB has an interval spanning zero. ULR retains the training images
and their depths, with 0.4--1.0\,GB for the 8-bit color images alone.

REFRAME gives the highest mean PSNR among the mesh renderers on Garden
and Counter. Its specular output became negligible on four of the six
captures, including Counter. These scores describe the completed runs
under our initialization. Supplement~S3 documents the training history.

The neural texture requires a network evaluation per pixel. Adding
gap views gains 1.58 and 1.29\,dB on Garden and Counter and changes
PSNR by $-0.18$\,dB on Kitchen, with an interval spanning zero. With
photographs alone, both ULR and the neural texture exceed diffuse on
all three original arcs. On the same meshes, photo SH3 trails diffuse
on all three. On the far views, ULR leads diffuse by 0.76, 0.47 and
1.03\,dB, while the photo neural texture changes PSNR by $-0.44$,
$-0.07$ and $+1.32$\,dB. The ridge-regularized SH3 texture also
leads diffuse in each of these groups.

The three approaches differ in what limits the predicted color as
the viewing direction moves away from the observations. ULR blends
colors sampled from photographs. The neural texture learns local
features, but a single decoder maps those features and the viewing
direction to color across the surface. In the SH texture the
directional coefficients themselves vary locally. Sharing the decoder
may help transfer information between patches, much as sharing across
surface points helped fill the missing cone in the experiment of
\citet{wood2000surface}. The neural texture also changes the features and their resolution,
so we cannot isolate the effect of sharing. On these meshes, two
different ways of representing view dependence retain an advantage
over diffuse where photo SH3 loses it.

\subsection{Captures with Glossy Objects}
\label{sec:glossy}

\begin{table*}[t]
  \caption{Glossy objects, one arc per scene. Metrics and boldface follow Table~\ref{tab:extrap}. REFRAME produced negligible specular color on all three scenes. Supplement~S3.1 gives the comparisons inside the gloss mask.}
  \label{tab:glossy}
  \centering\small\setlength{\tabcolsep}{5pt}
  \begin{tabular}{@{}lccccccccc@{}}
    \toprule
    & \multicolumn{3}{c}{Sedan (37 views)} & \multicolumn{3}{c}{Toycar (34 views)} & \multicolumn{3}{c}{Gardenspheres (41 views)} \\
    \cmidrule(lr){2-4} \cmidrule(lr){5-7} \cmidrule(l){8-10}
    Method & PSNR$\uparrow$ & SSIM$\uparrow$ & LPIPS$\downarrow$ & PSNR$\uparrow$ & SSIM$\uparrow$ & LPIPS$\downarrow$ & PSNR$\uparrow$ & SSIM$\uparrow$ & LPIPS$\downarrow$ \\
    \midrule
    Diffuse & 22.28 & 0.552 & 0.365 & 19.88 & 0.499 & 0.306 & 19.47 & 0.452 & 0.297 \\
    Photo SH3 & 18.50 & 0.434 & 0.466 & 19.12 & 0.427 & 0.339 & 17.61 & 0.332 & 0.307 \\
    Photo SH1 & 21.82 & 0.539 & \textbf{0.356} & 19.99 & 0.518 & 0.277 & 19.19 & 0.446 & \textbf{0.261} \\
    SH3 + gap & 22.26 & 0.549 & 0.423 & \textbf{21.55} & 0.562 & 0.257 & 20.01 & 0.459 & 0.281 \\
    SH1 + gap & \textbf{23.13} & \textbf{0.589} & 0.362 & 21.25 & \textbf{0.584} & \textbf{0.256} & \textbf{20.38} & \textbf{0.498} & 0.288 \\
    \midrule
    ULR & 23.23 & 0.636 & 0.284 & 21.38 & 0.584 & 0.274 & 20.03 & 0.474 & 0.316 \\
    REFRAME & 23.07 & 0.628 & 0.296 & 22.57 & 0.622 & 0.229 & 20.31 & 0.528 & 0.310 \\
    \emph{2DGS teacher} & \emph{22.45} & \emph{0.586} & \emph{0.387} & \emph{22.59} & \emph{0.590} & \emph{0.210} & \emph{20.72} & \emph{0.466} & \emph{0.272} \\
    \bottomrule
  \end{tabular}
\end{table*}

\begin{figure*}[t]
  \centering
  \hdr{.140}{Held-out view}\hdr{.122}{Diffuse}\hdr{.122}{Photo SH3}\hdr{.122}{ULR}\hdr{.122}{2DGS teacher}\hdr{.122}{SH1 + gap}\hdr{.122}{SH3 + gap}\hdr{.122}{Ground truth}\par
  \includegraphics[width=\textwidth,trim=0 0 0 9.7bp,clip]{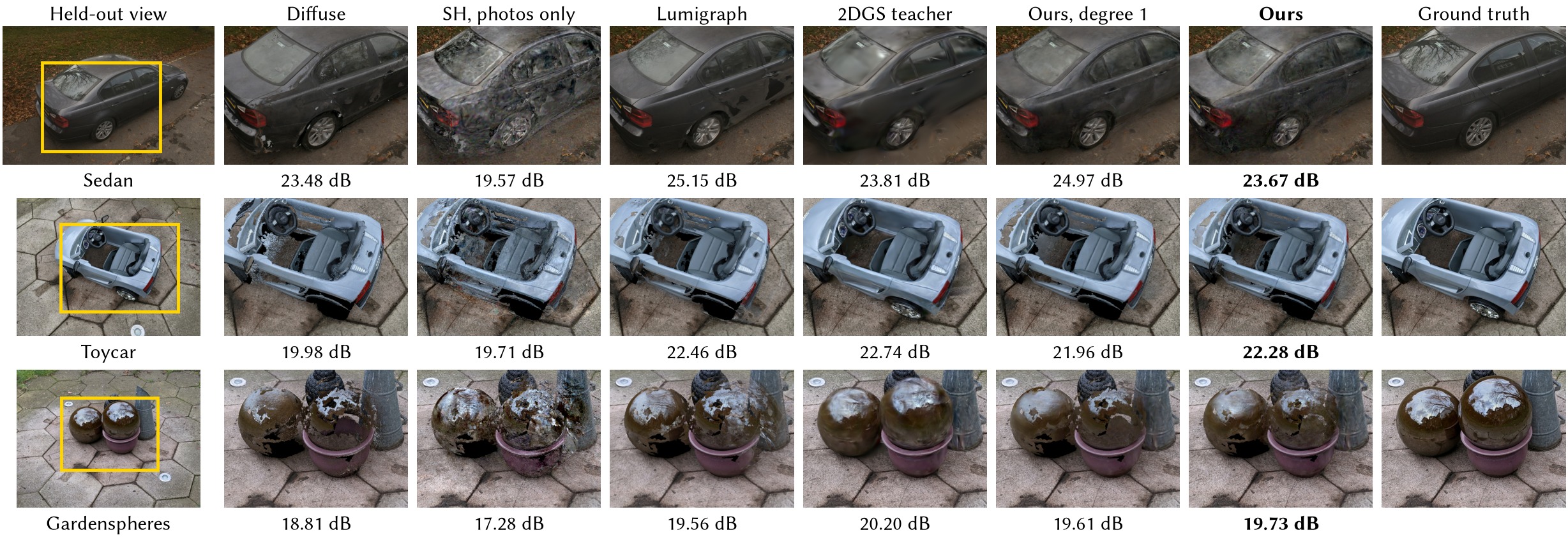}
  \caption{Sedan, Toycar and Gardenspheres. The SH3 gains over photo SH3 are
  4.11, 2.57 and 2.45\,dB, each within 0.15\,dB of its scene median. The
  photographs are $22$--$25\dg$ from the nearest training camera. Adding gap
  views reduces grain. The trees reflected in the glass and the spheres
  remain indistinct even in the teacher. Scores refer to the covered area of
  the full frame. Black marks missing geometry.}
  \Description{A car, a toy car and two reflective garden spheres appear in
  rows with a full photograph and seven corresponding crops. The teacher and
  supervised fits have softer reflections than the photographs.}
  \label{fig:glossy}
\end{figure*}

We use one arc and one seed per glossy capture (Table~\ref{tab:glossy}).
On Toycar and Gardenspheres, the two orbits that reach unusually high
elevations, the planner exhausts useful candidates at 214 views. For
75\% of sampled surface points on Toycar and 45\% on Gardenspheres,
the training cameras alone cover at least eight of the 32 direction
bins on each point's local hemisphere. The corresponding fraction
on the other captures is 6--23\%.

Across the three glossy captures, photo SH3 trails diffuse by 3.78, 0.76
and 1.86\,dB on average. Its relative
PSNR declines with distance in each scene, yet Sedan and Gardenspheres
already favor diffuse within $15\dg$ by 1.52 and 0.75\,dB. Toycar favors SH3 by 0.37\,dB near the cameras. At $30\dg$ or more,
the deficits reach 5.22, 3.05 and 2.97\,dB, with just three views in this
group on Toycar.

Gap views improve PSNR on all 112 photographs at both tested degrees.
The gains over the matched photo-only fits are 3.76, 2.43 and
2.41\,dB at degree~3 and 1.31, 1.26 and 1.19\,dB at degree~1. SH1 + gap
also leads diffuse on all three scene means. On Sedan, where even the teacher
renders much of the car as matte, SH3 + gap nearly matches diffuse
in mean PSNR (22.26 vs.\ 22.28\,dB). Its mean LPIPS is worse than
that of diffuse (0.423 vs.\ 0.365, Table~\ref{tab:glossy}), with a loss on all 37 views.
On Gardenspheres, a grass artifact close to the camera in the teacher
appears as a smear on the paving in the texture.

The scores within the gloss mask favor a higher degree. The mask includes
4.0\%, 2.0\% and 2.2\% of covered pixels.
The teacher used to construct it misses sharp reflections, including
trees reflected in the car windows and the spheres (Figure~\ref{fig:glossy}). Inside this mask SH3 + gap
exceeds SH1 + gap by 0.19, 0.28 and 0.57\,dB. Lowering the threshold
from 0.1 to 0.05 expands the mask to 16--19\%. Only on Toycar does
the 95\% interval still lie entirely above zero (Supplement~S3.1).

Over all covered pixels, SH1 + gap leads SH3 + gap by 0.87\,dB on Sedan
and 0.37\,dB on Gardenspheres. Toycar favors SH3 by 0.30\,dB with an
interval spanning zero. On two captures, the degree preferred by the
whole-image score thus differs from the degree preferred on the most
strongly view-dependent pixels identified by the teacher.

\subsection{Perceptual Quality, Motion and Deployment}
\label{sec:cost}

\begin{table}[t]
\caption{SH1 + gap minus the fit-grid winner chosen by PSNR.
Lower LPIPS is better. Wins follow each metric's preferred direction.
Fades have PSNR only, so the Kitchen comparator here is unfaded photo SH1.}
\label{tab:perceptual}
\centering\scriptsize\setlength{\tabcolsep}{1.3pt}
\begin{tabular*}{\linewidth}{@{\extracolsep{\fill}}llrrr@{}}
\toprule
Scene & Metric & Mean & 95\% interval & Wins\\
\midrule
Garden & PSNR & $+0.625$ & $[+0.562, +0.691]$ & 44/49 \\
 & SSIM & $+0.0169$ & $[+0.0118, +0.0217]$ & 42/49 \\
 & LPIPS & $+0.0176$ & $[+0.0124, +0.0224]$ & 0/49 \\
\midrule
Counter & PSNR & $+1.002$ & $[+0.739, +1.254]$ & 58/61 \\
 & SSIM & $+0.0567$ & $[+0.0401, +0.0709]$ & 61/61 \\
 & LPIPS & $-0.0189$ & $[-0.0254, -0.0114]$ & 58/61 \\
\midrule
Kitchen & PSNR & $+1.060$ & $[+0.893, +1.235]$ & 72/72 \\
 & SSIM & $+0.0360$ & $[+0.0262, +0.0452]$ & 67/72 \\
 & LPIPS & $-0.0142$ & $[-0.0181, -0.0105]$ & 65/72 \\
 
\bottomrule
\end{tabular*}
\end{table}

The far-view PSNR gains do not imply lower LPIPS on every scene. Against
the strongest fit-grid alternatives, SH1 + gap improves
PSNR and SSIM on all 44 far views. LPIPS improves on all 28 Counter
and Kitchen far views. On Garden, LPIPS increases on all 49 test views,
including the 16 far views and the 44 views with a PSNR gain
(Table~\ref{tab:perceptual}). On Counter and Kitchen, 56 and 65 photographs
improve on all three metrics.

At matched degree, SH1 + gap improves PSNR over photo SH1 on all 294
original photographs across the six
scenes. The LPIPS win counts in scene order are 8/49, 61/61, 65/72,
14/37, 29/34 and 0/41. On Gardenspheres, SSIM improves on every view,
with the mean rising from 0.446 to 0.498, while LPIPS rises from
0.261 to 0.288. On Garden, increasing the matched degree to three
brings LPIPS wins to 41/49. Against diffuse, SH1 + gap wins on
71/71 far views by PSNR and 50/71 by LPIPS. The photometric gain
is more consistent across scenes and degrees than the perceptual gain.

We assess temporal stability in the three core scenes by tracking mesh
points along smooth camera paths. We adapt temporal warping error
\citep{lai2018blind} to measure the mean absolute second difference of
rendered color over three frames.
At degree~3, adding gap views lowers this measure on all 678 evaluated
frames inside the sectors. The path means fall from 1.66 to 1.25 on
Garden, 1.09 to 0.68 on Counter and 1.19 to 0.89 on Kitchen, in 8-bit
levels (Supplement~S6.2). At SH1 the corresponding mean reductions
are 20.8\%, 33.4\% and 25.0\%.

These bilinear renders use no mipmaps, so even the diffuse texture
registers frame-to-frame changes as fine detail moves across pixels.
At fixed surface points evaluated without resampling, the textures'
mean second differences are below 0.02 levels. Both smoothing and the
removal of spurious detail can reduce image fluctuations. By this
measure, gap views improve temporal stability on all three core paths.

Reducing the degree lowers the work per pixel and the amount of texture
storage. In Unity on an RTX~4090 the SH3 scene medians span 0.215--0.338\,ms
at $3840\times2160$ over recorded GPU frames, covering 99.2--100\%
of attempts. At SH1 the medians are 0.115--0.178\,ms with timings
available on 70.8--87.3\% of frames. With RGBA8
packing and mipmaps the textures occupy 157\,MB at degree~1 and 358\,MB
at degree~3, plus 48--50\,MB for geometry. A separate offline BC7 layout
uses 29.36\,MB for the two finest-level textures at degree~1
and loses 0.24, 0.08 and 0.21\,dB relative to its own floating-point
reference. The sparse
export removes only 0.2--0.4\% of tiles, too few to pay for their borders.
Supplementary Sections~S6 and S7 give timing coverage, compression losses and
Unity frames.

\section{Discussion}
\label{sec:discussion}

The best SH degree for a path depends on the directions sampled by
the photographs and how the coefficients are fitted. On the far Kitchen views,
ridge changes the SH3 margin over diffuse from $-3.49$ to $+0.46$\,dB
(Table~\ref{tab:grid}). Ridge adds no shader cost, and weight 0.1 is a
starting point under the loss normalization in Section~\ref{sec:method}.
Leverage can flag weakly supported regions along a proposed path using
only the mesh and camera poses (Equation~\eqref{eq:leverage}). Even a
well-supported fit can reproduce registration and geometry errors as
angular variation. The share of far views changes with sector placement,
so a whole-arc mean is most informative when the test views represent
the intended path.

Gap supervision depends on where the virtual views are placed and how
accurately the teacher renders them. These targets transfer the inductive bias
of a model fitted to the same photographs. Each target constrains the sum
of the diffuse color and the directional residual, so it can change both.
Rendering the frozen photo-only diffuse texture favors a zero residual
during fitting. A display fade attenuates the residual at render time
when refitting is impractical. At degree three, teacher targets outperform
both controls on the three original core arcs (Table~\ref{tab:coverage}).
Under strong distance-dependent corruption in the synthetic scene,
near-view supervision gives higher PSNR than gap supervision
(Table~\ref{tab:synthetic-arc}).

The degree choice also depends on which details the asset must preserve
and how much storage is available. With the reference teacher, SH2
retains much of SH3's near-view accuracy with fewer coefficients
(Table~\ref{tab:degree}). On Sedan and Gardenspheres, SH1 with gap views
leads SH3 over the whole image, and SH3 leads inside the gloss mask at the
reported threshold. A target can suppress both spurious highlights and
real reflections that the teacher fails to reproduce. Whole-image scores
can hide either change when reflective regions occupy few pixels, and
the auxiliary teacher used to estimate the gloss mask misses some sharp
reflections.

\section{Limitations}
\label{sec:limitations}

Comparisons between splits also reflect changes in the training set and
the mesh. The original core arcs use about 15\% fewer training photographs
than the interleaved splits, and their meshes come from different image
sets. Fits within an arc share photographs and geometry. As the camera
moves, visibility, projected detail and reconstruction errors can all
contribute to the paired trend.

The atlas can couple unrelated surfaces through bilinear filtering near
small UV charts. A hit in a grid cell does not certify correspondence at a
chart boundary, and we have no separate measurement of seam error. A coarser
grid changes both parameter count and sharing, and the neural comparison
changes the decoder as well. The leverage calculation models one cell at a
time and omits these interactions, the separate diffuse grid and joint
optimization. Its scale depends on the ridge parameter. Grouping angles
into bins also leaves some variation within each group.

The textures encode appearance under the captured illumination. Relighting
requires a different image formation model. The auxiliary gloss mask
estimates view dependence through a teacher
that can absorb exposure and alignment errors. Sharp mirror reflections
remain poorly reproduced by the teachers and textures alike. Missing
geometry limits all texture fits. Scores over mesh coverage describe
appearance on the reconstructed surface and omit regions the scan lacks.

The photo-only grid varies one choice at a time. Weaker ridge weights and one
joint setting, degree one with ridge 0.1, did not improve on it, but
we cannot bound the gain from a full joint search over degree and
penalty. The frozen-diffuse targets use one weight and the reference
seed. Cells that no photograph saw keep their initial gray in those
targets. Matching the photo loss also leaves the photo sampling
budget different.

Smoother renderings could contribute to both higher PSNR and less flicker.
We lack a blur-matched control to quantify that contribution.

The arc comparisons share inputs. The nine core arcs come from three
orbits with overlapping training sets.
The three glossy captures each have one holdout and one student seed.
Camera calibration uses the full capture. The width and axis of the
held-out sector were known when we chose the virtual camera rotation
range (Section~\ref{sec:views}). The spherical-band comparison
uses one random draw per scene from a pool with coverage-aware aiming.
The three student runs share a teacher.

The block intervals describe variation along each ordered sequence. They
omit draws missing a required group and do not account for multiple
comparisons or variation across camera draws, teachers or scenes. The
synthetic error study illustrates a failure mode without calibrating
teacher reliability for a new scan.

\section{Conclusion}

On fixed meshes, the PSNR advantage of a reference SH3 texture over
diffuse falls from near to far views on every one of 12 held-out arcs.
Whether it crosses zero depends on the scene and the fitting objective.
On all 44 far views of the three original core arcs, SH3 with a common ridge
weight beats diffuse, which in turn beats the reference SH3 fit.

A camera path can leave frequently photographed surfaces weakly
constrained. Local leverage helps identify such directions before
test colors are available. Supervising them with a second model of the
same photographs yields further gains. SH1 with gap views exceeds the
strongest tested photo-only SH alternatives by 0.62--1.00\,dB on the
three original core arcs, including gains on all 44 far views. The
benefit to perceptual similarity varies, and erroneous targets can
reduce accuracy below diffuse.

Teacher predictions are used during fitting. The final asset retains the
mesh and UV atlas and uses two textures and a fragment shader.

Photographs are available from the \href{https://jonbarron.info/mipnerf360/}{Mip-NeRF~360}
and \href{https://dorverbin.github.io/refnerf/}{Ref-NeRF} projects. We supply
the splits and paired PSNRs for all 12 real-scene arcs in
\texttt{arc\_splits.csv} and the per-view scores for the fits and display
controls in \texttt{arc\_scores.csv} (Supplement~S1). Upon publication, we
will release the training code, reconstructed meshes and full sets of
teacher renders.

\bibliographystyle{ACM-Reference-Format}
\bibliography{references}
\end{document}